\documentclass[10pt,twocolumn,letterpaper]{article}
\usepackage[pagenumbers]{cvpr}
\usepackage[T1,OT1]{fontenc} 
\usepackage{amsmath,amssymb}
\usepackage{booktabs,longtable,array,makecell,colortbl}
\usepackage{xcolor}
\usepackage{graphicx}
\usepackage{microtype}
\usepackage[pagebackref,breaklinks]{hyperref}
\usepackage{url}
\hypersetup{colorlinks=true,linkcolor=black,citecolor=black,urlcolor=blue}

\definecolor{todored}{RGB}{160,40,40}

\newcolumntype{T}[1]{>{\raggedright\arraybackslash}p{#1}}
\usepackage{float}
\usepackage{stfloats}
\usepackage{fvextra}
\newcommand{\tableyes}{{\normalsize$\checkmark$}}

\newcommand{\hd}[1]{\multicolumn{1}{c}{\makecell[c]{\small #1}}}
\newcommand{\best}[1]{\textbf{#1}}

\newcommand{\rowstrut}{\rule{0pt}{2.30ex}}
\newcommand{\model}[1]{\rowstrut #1}

\newcommand{\bestrow}{\rowcolor{bestrow}[\tabcolsep][\tabcolsep]}
\definecolor{bestrow}{RGB}{239,237,251}
\definecolor{secondrow}{RGB}{248,247,253}
\newcommand{\secondrow}{\rowcolor{secondrow}[\tabcolsep][\tabcolsep]}

\title{EarthArena: Benchmarking Agents on Real-world, Long-Horizon Scientific Tasks in Earth Observation}
\author{Bingxian Wu, Zhounan Yu, Jin Bai, Zhuoxuan Li, Yidan Zhang, Tang Liu, Yukun Yan, Ling Yao, Zonghao Guo, Maosong Sun}
\definecolor{preprintabstract}{RGB}{235,242,248}
\definecolor{preprintheading}{RGB}{37,63,85}
\newcommand{\preprintauthor}[2]{\mbox{\textbf{#1}\textsuperscript{#2}}}

\begin{document}
\setcounter{dbltopnumber}{1}
\raggedbottom
\frenchspacing

\twocolumn[{%
{\centering\LARGE\bfseries
EarthArena: Benchmarking Agents on Real-world,\\
Long-Horizon Scientific Tasks in Earth Observation\par}
\vspace{1.25em}
{\centering\normalsize
\preprintauthor{Bingxian Wu}{1,3,*}\quad
\preprintauthor{Zhounan Yu}{1,3,*}\quad
\preprintauthor{Jin Bai}{3,*}\quad
\preprintauthor{Zhuoxuan Li}{2}\quad
\preprintauthor{Yidan Zhang}{3,4}\par
\vspace{0.25em}
\preprintauthor{Tang Liu}{1,\ensuremath{\dagger}}\quad
\preprintauthor{Yukun Yan}{2}\quad
\preprintauthor{Ling Yao}{3}\quad
\preprintauthor{Zonghao Guo}{2,\ensuremath{\dagger}}\quad
\preprintauthor{Maosong Sun}{2}\par}
\vspace{0.8em}
{\centering\small
\textsuperscript{1}State Key Laboratory of Resources and Environmental Information System,\par
Institute of Geographic Sciences and Natural Resources Research, CAS\par
\textsuperscript{2}Tsinghua University\qquad
\textsuperscript{3}University of Chinese Academy of Sciences\par
\textsuperscript{4}Aerospace Information Research Institute, CAS\par}
\vspace{0.45em}
{\centering\small
\href{mailto:wubingxian24@mails.ucas.edu.cn}{\nolinkurl{wubingxian24@mails.ucas.edu.cn}}\quad
\href{mailto:liut@lreis.ac.cn}{\nolinkurl{liut@lreis.ac.cn}}\quad
\href{mailto:guozonghao96@outlook.com}{\nolinkurl{guozonghao96@outlook.com}}\par}
\vspace{1.1em}
\noindent\begingroup%
\setlength{\fboxsep}{10pt}%
\colorbox{preprintabstract}{%
\begin{minipage}{\dimexpr\textwidth-2\fboxsep\relax}
{\centering\bfseries\textcolor{preprintheading}{Abstract}\par}
\vspace{0.45em}
\noindent
Scientific investigations in Earth observation (EO) rely heavily on rigorous spatiotemporal reasoning and physical modeling, combining multi-source heterogeneous sensor data, geospatial processing pipelines, and interdisciplinary analysis into long-horizon workflows with interdependent stages. Spatiotemporal misalignments, preprocessing errors, and physical inconsistencies can propagate through these workflows and undermine scientific conclusions. Yet existing benchmarks provide limited evidence of whether AI agents can maintain scientific validity throughout realistic EO investigations. We introduce \textsc{EarthArena}, a benchmark comprising 129 executable tasks derived from 36 peer-reviewed publications across diverse EO domains. Each case organizes interdependent tasks around a scientific question, with reference results and human-reviewed rubrics for evaluating answers, intermediate artifacts, and execution evidence. Scientific feedback supports revision after an unsuccessful initial submission, with at most two submissions per task. Across six models and three agent harnesses, the best-performing configuration achieves a case-averaged Rubric score of 43.92, indicating substantial room for improvement. Further analyses suggest that visual access can support geospatial data interpretation and result verification, while performance varies with context management, scientific feedback, and domain tool availability. Model rankings also shift across harnesses, underscoring the importance of evaluating the complete agent system. Together, these findings highlight the need for stronger visual understanding and harnesses tailored to scientific workflows to advance AI agents in Earth observation.
\end{minipage}}%
\endgroup\par
\vspace{1em}
\noindent\begin{minipage}{\textwidth}
\centering
\includegraphics[width=0.94\textwidth]{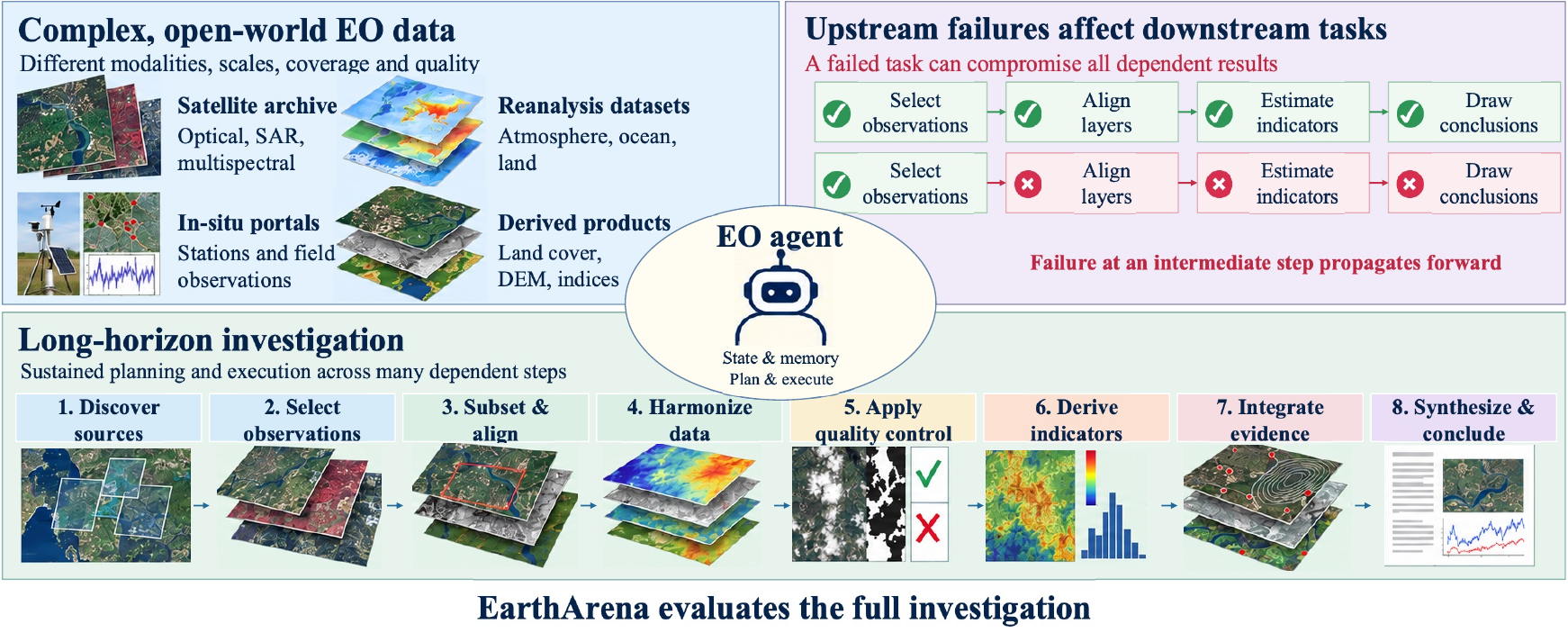}
\captionof{figure}{EarthArena evaluates long-horizon Earth observation investigations over heterogeneous data. The workflow links data discovery, preparation, analysis, and evidence synthesis; errors in an intermediate step can propagate to dependent results.}
\label{fig:motivation}
\end{minipage}\par
\vspace{0.8em}
}]
\begingroup
\renewcommand{\thefootnote}{\fnsymbol{footnote}}
\footnotetext[1]{Equal contribution.}
\footnotetext[2]{Corresponding authors.}
\endgroup

\clearpage

\section{Introduction}
\label{sec:introduction}
Recent advances in AI models and remote sensing tools have enabled Earth observation (EO) agents to perform geospatial analyses involving multiple steps. ThinkGeo supports planning over satellite and aerial imagery, EarthAgent enables quantitative analysis across diverse EO data, and OpenEarthAgent integrates imagery, GIS layers, and rasters for geospatial analysis \citep{thinkgeo,earthagent,openearthagent}. These systems demonstrate progress in translating user requests into sequences of analytical operations. Whether these capabilities can support scientific investigations remains an open question. Scientific investigations in Earth observation require agents to address geoscientific questions through dependent analyses of heterogeneous observations and draw conclusions supported by appropriate data and methods.

Scientific EO investigations require suitable observations, appropriate analytical methods, and consistent use of intermediate results across stages \citep{reichstein2019earth}. Agents undertaking these investigations must meet the same requirements throughout extended workflows. For example, estimating area loss at Longbasaba Glacier requires delineating boundaries from images with comparable spatial coverage across years and using those boundaries in subsequent area calculations \citep{ea-wei2021}. This process couples visual interpretation with geospatial computation. Inconsistent boundary delineation can affect the estimated change even when the area calculation is implemented correctly. Scientific validity therefore depends on the suitability of the selected data, the methods used to produce intermediate artifacts, and the use of those artifacts in subsequent analyses. These demands motivate examining how visual understanding and harness design support scientifically valid execution throughout an investigation.

Existing scientific benchmarks evaluate computation and research replication
based on published studies \citep{scienceagentbench,paperbench}, while EO
benchmarks assess geospatial reasoning and analysis
\citep{thinkgeo,earthagent,openearthagent}. These evaluations provide limited
evidence of whether agents can satisfy scientific requirements across
dependent stages of an EO investigation. Addressing this gap requires tasks
grounded in real research and evaluation criteria that account for the
scientific meaning of the data, methods, and intermediate results.
Published studies provide a foundation, but turning them into executable
tasks and reliable rubrics requires substantial expert effort to verify
data access, reconstruct analyses, and establish criteria for intermediate
results.

We introduce \textsc{EarthArena}, a benchmark comprising 36 cases and 129
executable tasks derived from published EO studies. We combine reference
execution and expert review to establish executable cases, reference
results, and rubrics reflecting the scientific requirements of each task.
Each case centers on a scientific question, with later tasks using
intermediate artifacts produced by the agent. An independent evaluator
assesses answers, artifacts, and execution evidence against these rubrics
and reference results. If the first submission does not pass, the agent
receives scientific feedback and may revise and resubmit once.

We evaluate six models across three agent harnesses. The best-performing
configuration achieves a case-averaged Rubric score of 43.92, and model
rankings change across harnesses. These results show the importance of
evaluating the complete agent system. Further analyses examine how visual
access, context management, scientific feedback, and domain tool availability
affect performance, alongside a systematic analysis of failure modes.

Our contributions are threefold:
\begin{itemize}
    \item We introduce \textsc{EarthArena}, a benchmark of 36 Earth observation
    cases and 129 executable tasks that evaluates whether agents can use
    their own intermediate artifacts in dependent analyses and draw
    conclusions supported by the resulting evidence.
    \item We develop a process for turning published Earth observation
    studies into executable cases by verifying data access and reference
    analyses, incorporating expert review, and defining rubrics that
    capture the scientific requirements of each task.
    \item We evaluate six models across three agent harnesses and
    compare agent performance under different settings for visual access,
    context management, scientific feedback, and domain tool availability.
    We also conduct a systematic analysis of failure modes.
\end{itemize}

\begin{table*}[t]
\providecommand{\tableyes}{{\normalsize$\checkmark$}}
\caption{Comparison with representative agent benchmarks.}
\label{tab:benchmark-comparison}
\centering
\setlength{\tabcolsep}{2pt}
\renewcommand{\rowstrut}{\rule[-3pt]{0pt}{14.4pt}}
\renewcommand{\arraystretch}{1.04}
\resizebox{\textwidth}{!}{%
\begin{tabular}{@{}l l l c c c r c l@{}}
\toprule
Benchmark & \hd{Domain} & \hd{Task sources} & \hd{Data\\acquisition} & \hd{Multi-\\turn} & \hd{Scientific\\feedback} & \hd{Step} & \hd{EO\\rubric} & \hd{Evaluation} \\
\midrule
\rowstrut PaperBench~\citep{paperbench} & ML & 20 publications & \tableyes & $\times$ & $\times$ & -- & $\times$ & Answer + Process \\
\rowstrut BixBench~\citep{bixbench} & Biology & Research workflows & $\times$ & $\times$ & $\times$ & -- & $\times$ & Answer \\
\rowstrut GAIA2~\citep{gaia2} & General &  Simulated environments & $\times$ & \tableyes & $\times$ & -- & $\times$ & Action + Process \\
\rowstrut ScienceAgentBench~\citep{scienceagentbench} & Science & 44 publications & $\times$ & $\times$ & $\times$ & -- & $\times$ & Answer + Process \\
\midrule
\rowstrut ThinkGeo~\citep{thinkgeo} & EO & EO datasets & $\times$ & $\times$ & $\times$ & 3.7 & $\times$ & Answer + Process \\
\rowstrut Earth-Bench~\citep{earthagent} & EO & EO datasets & $\times$ & $\times$ & $\times$ & 5.4 & $\times$ & Answer + Process \\
\rowstrut OpenEarthAgent~\citep{openearthagent} & EO & EO datasets & $\times$ & $\times$ & $\times$ & 5.1 & $\times$ & Answer + Process \\
\rowstrut DORA~\citep{dora} & EO & Real-world disaster events & $\times$ & $\times$ & $\times$ & 6.8 & $\times$ & Answer + Process \\
\rowstrut TerraBench~\citep{terrabench} & EO & Research workflow & \tableyes & $\times$ & $\times$ & -- & $\times$ & Answer + Process \\
\midrule
\rowcolor{bestrow}[\tabcolsep][\tabcolsep]
\rowstrut \textbf{EarthArena} (ours) & EO & 36 EO publications & \tableyes & \tableyes & \tableyes & 50.4 & \tableyes & Answer + Process \\
\bottomrule\end{tabular}%
}

\end{table*}

\section{Related work}
\label{sec:related-work}
\subsection{Scientific agents and scientific task benchmarks}
PaperBench evaluates research replication with hierarchical rubrics
\citep{paperbench}; ScienceAgentBench tests individual paper-derived,
data-driven tasks \citep{scienceagentbench}. BixBench evaluates multi-step
biological data analysis and interpretation \citep{bixbench}.
ScienceWorld studies reasoning in a simulated scientific environment
\citep{wang2022scienceworld}, while MLAgentBench, MLE-bench, and RE-Bench
assess machine-learning experimentation and engineering
\citep{mlagentbench,mlebench,rebench}. CORE-Bench evaluates computational
reproducibility from published artifacts \citep{corebench}.
EarthArena adopts paper grounding and outcome-based assessment while
preserving dependencies among heterogeneous geoscience data and products.

\subsection{Earth observation agents and benchmarks}
The EO benchmarks in Table~\ref{tab:benchmark-comparison} emphasize
tool-grounded reasoning. ThinkGeo evaluates multi-step planning over
satellite and aerial imagery, with step-wise and final-answer assessment
\citep{thinkgeo}. Earth-Bench covers quantitative analysis across RGB,
spectral observations, and EO products \citep{earthagent}.
OpenEarthAgent couples queries with imagery, GIS layers, and rasters
for structured geospatial tool use \citep{openearthagent}.
DORA grounds disaster perception, spatial analysis, evacuation planning,
and report synthesis in real-world disaster events \citep{dora}.

TerraBench combines EO imagery, gridded environmental data, GIS, and
simulation in 403 tasks, including document-grounded verification,
with separate tool-use metrics and tolerance-aware numerical scoring
\citep{terrabench}.
EarthArena emphasizes paper-derived investigations organized into dependent
tasks, with rubrics linking scientific conclusions to reproduced references,
intermediate artifacts, and execution evidence.

\subsection{Long-horizon evaluation and data discovery}
Mind2Web studies cross-website generalization; WebArena evaluates
long-horizon web tasks, and GAIA tests browsing and tool use
\citep{mind2web,zhou2024webarena,mialon2024gaia}. GAIA2 evaluates adaptation
to asynchronous events under time constraints, with action-level
verification \citep{gaia2}. EarthArena targets scientific dependencies:
downstream analyses must preserve an artifact's spatial support,
temporal coverage, and physical meaning.
NASA-EO-Bench evaluates EO data discovery \citep{nasaeobench};
EarthArena connects retrieval to computation and interpretation, requiring
a relevant resource to become an accessible, scientifically compatible
input. Table~\ref{tab:benchmark-comparison} compares benchmark settings.

\begin{figure*}[t]
\centering
\includegraphics[width=\linewidth]{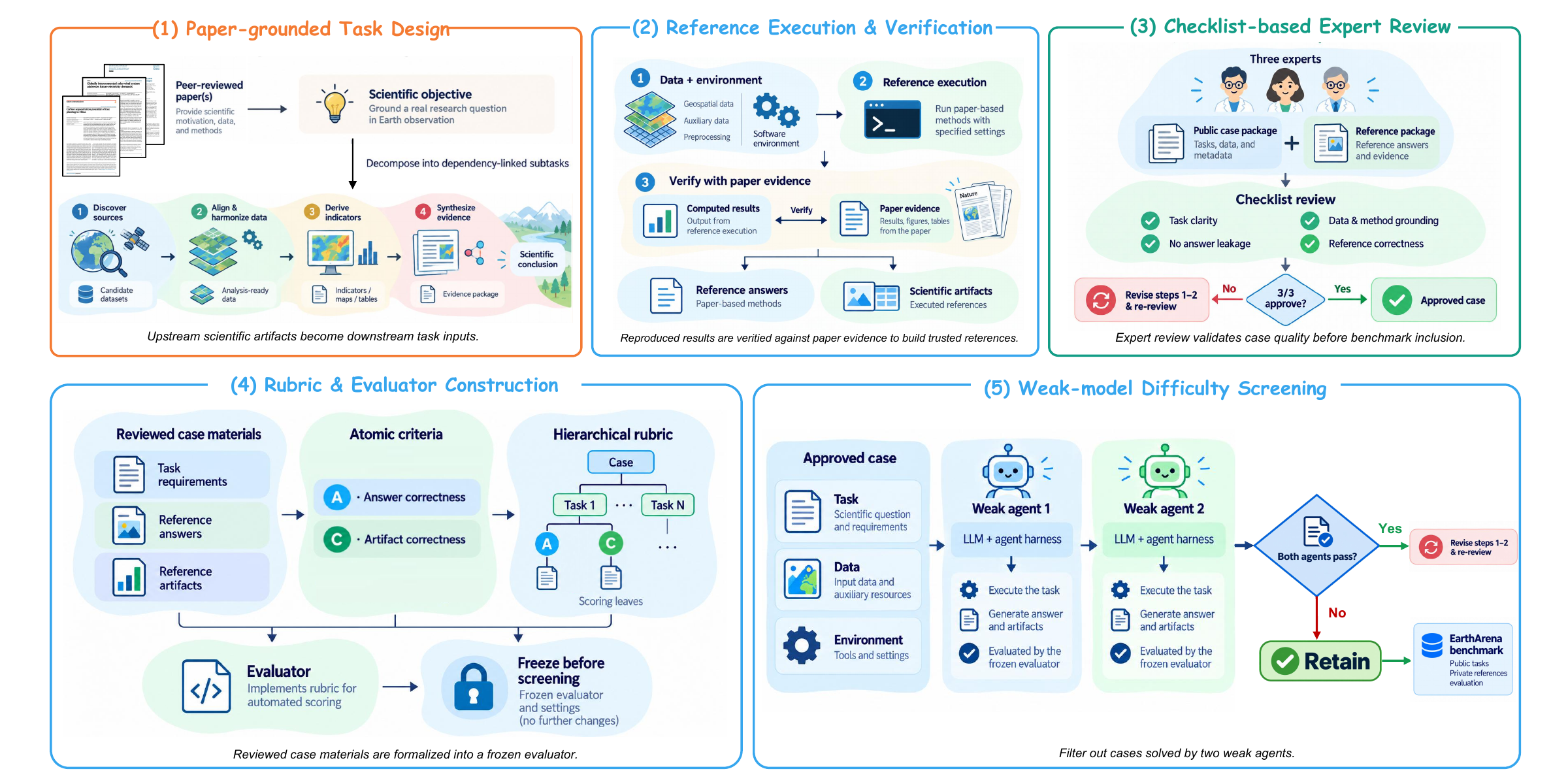}
\caption{EarthArena construction and quality control. Paper-grounded objectives are decomposed into dependent tasks; reference analyses are executed and checked against paper evidence, and experts review the case materials. A frozen rubric and evaluator support subsequent difficulty screening with two weaker agents.}
\label{fig:construction-validation}
\end{figure*}

\section{The EarthArena benchmark}
\label{sec:benchmark}

\begin{figure*}[!t]
\centering
\includegraphics[width=\textwidth]{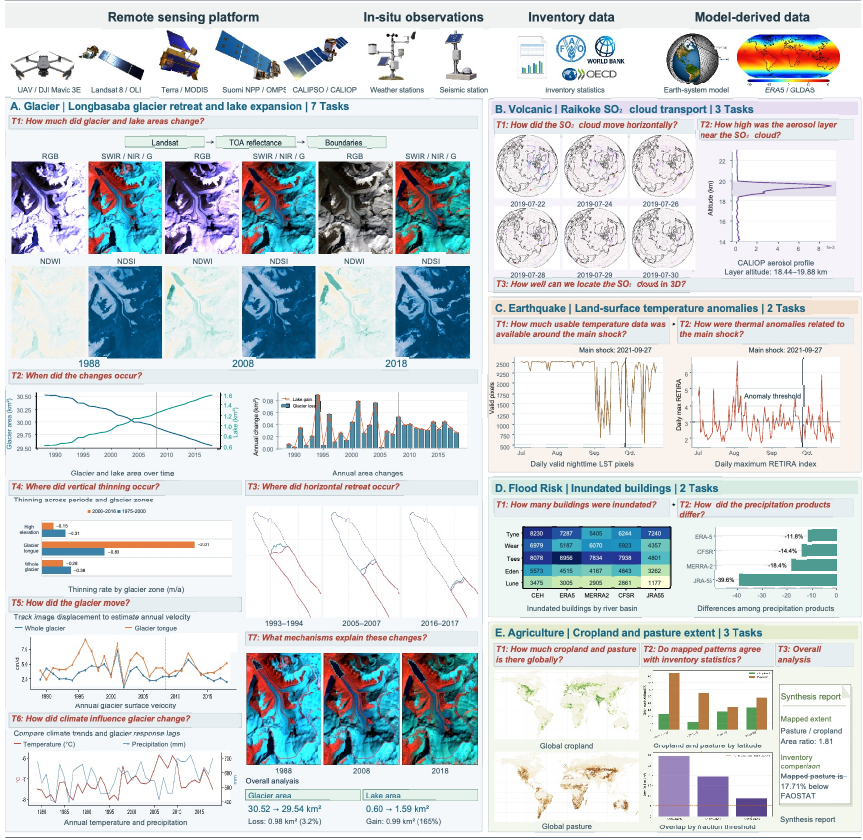}
\caption{Representative EarthArena cases span glacier and lake change (A), volcanic SO$_2$ transport (B), earthquake-related land-surface temperature anomalies (C), flood risk (D), and cropland and pasture extent (E). Each case links scientific questions and analytical outputs across tasks.}
\label{fig:case-illustration}
\end{figure*}

\subsection{Benchmark construction pipeline}
\label{sec:construction}

\begin{table*}[!t]

\centering
\caption{Performance and execution cost of six models across three harnesses on EarthArena. Higher task scores are better; the overall Rubric is on a 0--100 scale. Bold identifies the highest value in each score column within a harness; dark and light shading mark its highest and second-highest Rubric configurations, respectively.}
\label{tab:six-model-metrics-corrected}
\label{tab:main-results}
\setlength{\tabcolsep}{4.2pt}
\renewcommand{\arraystretch}{1.00}
\resizebox{0.92\textwidth}{!}{%
\begin{tabular}{@{}l r r r r r r@{}}
\toprule
& \multicolumn{3}{c}{\textbf{Execution Cost}} & \multicolumn{3}{c}{\textbf{Task Performance}} \\
\cmidrule(lr){2-4}\cmidrule(lr){5-7}
Model
& \hd{Tokens\\($\times 10^{4}$)}
& \hd{Time\\(min)}
& \hd{Rounds}
& \hd{Artifact\\correctness}
& \hd{Score\\answer}
& \hd{Rubric} \\
\midrule
\rowcolor{gray!16}\multicolumn{7}{l}{\textbf{Codex harness}} \\
\model{DeepSeek-V4.1-Flash} & 168.66 & 11.79 & 19.69 & 25.66 & 30.29 & 30.21 \\
\model{GLM-5.3-Flash} & 51.66 & 16.81 & 11.09 & 23.02 & 25.55 & 25.48 \\
\bestrow
\model{DeepSeek-V4-Pro} & 135.65 & 13.79 & 34.13 & \best{31.92} & \best{42.98} & \best{40.55} \\
\secondrow
\model{GPT-6-Luna} & 22.21 & 14.30 & 10.11 & 25.56 & 35.58 & 32.16 \\
\model{Qwen3.6-35B-A3B} & 26.63 & 11.70 & 8.20 & 9.85 & 9.41 & 9.58 \\
\model{Qwen3.8-27B} & 53.80 & 17.62 & 8.55 & 9.89 & 12.00 & 12.49 \\
\rowcolor{gray!16}\multicolumn{7}{l}{\textbf{Claude Code harness}} \\
\bestrow
\model{DeepSeek-V4.1-Flash} & 143.06 & 12.44 & 55.28 & 24.90 & \best{37.32} & \best{34.51} \\
\model{GLM-5.3-Flash} & 55.15 & 17.70 & 26.26 & 13.25 & 15.37 & 15.35 \\
\secondrow
\model{DeepSeek-V4-Pro} & 139.90 & 15.15 & 54.59 & \best{26.86} & 34.55 & 34.44 \\
\model{GPT-6-Luna} & 22.45 & 17.00 & 27.10 & 15.52 & 14.66 & 15.13 \\
\model{Qwen3.6-35B-A3B} & 68.49 & 16.85 & 31.91 & 7.11 & 9.84 & 10.14 \\
\model{Qwen3.8-27B} & 68.05 & 16.74 & 32.62 & 6.48 & 11.00 & 10.89 \\
\rowcolor{gray!16}\multicolumn{7}{l}{\textbf{DeepSeek harness}} \\
\model{DeepSeek-V4.1-Flash} & 310.34 & 12.45 & 70.14 & \best{32.84} & 42.09 & 39.26 \\
\model{GLM-5.3-Flash} & 137.29 & 16.73 & 35.04 & 17.36 & 20.18 & 18.94 \\
\secondrow
\model{DeepSeek-V4-Pro} & 245.53 & 13.08 & 60.59 & 31.52 & 41.26 & 39.61 \\
\bestrow
\model{GPT-6-Luna} & 37.82 & 8.73 & 27.31 & 31.68 & \best{47.92} & \best{43.92} \\
\model{Qwen3.6-35B-A3B} & 99.83 & 15.48 & 48.32 & 13.41 & 13.80 & 15.01 \\
\model{Qwen3.8-27B} & 94.44 & 17.36 & 36.90 & 11.33 & 11.38 & 13.01 \\
\bottomrule
\end{tabular}%
}
\end{table*}

Construction follows four stages: paper-grounded task design, reference
execution and verification, checklist-based expert review, rubric and
evaluator construction. We begin with 10,636 publications represented in
NASA-EO-Bench and linked through the NASA Earth Observation Knowledge Graph
\citep{nasaeobench}. LLM-assisted screening selects 500 candidates with
concrete scientific objectives and recoverable data and methods, filtering
out inaccessible proprietary inputs and undocumented manual intervention.
For each candidate, we define a bounded scientific objective and the tasks
and artifacts needed to address it.

\setcounter{table}{2}
\begin{table*}[t]
  \centering
  \caption{\textbf{Visual access on EarthArena-Lite with the DeepSeek harness.} $+$ Vision provides an image-reading tool. Bold marks the higher score for each model.}
  \label{tab:visual-access}
  \small
  \setlength{\tabcolsep}{4.2pt}
  \renewcommand{\arraystretch}{1.10}
  \resizebox{0.96\textwidth}{!}{%
  \begin{tabular}{@{}lcccccc@{}}
    \toprule
    & \multicolumn{3}{c}{\textbf{Execution Cost}}
    & \multicolumn{3}{c}{\textbf{Task Performance}} \\
    \cmidrule(lr){2-4}\cmidrule(lr){5-7}
    Model
      & \makecell{Tokens\\($\times 10^4$) $\downarrow$}
      & \makecell{Time\\(min) $\downarrow$}
      & \makecell{Rounds\\$\downarrow$}
      & \makecell{Artifact\\correctness $\uparrow$}
      & \makecell{Answer\\$\uparrow$}
      & \makecell{Rubric\\$\uparrow$} \\
    \midrule
GLM-5.3-Flash & 226.9 & 56.0 & 38.0 & \best{13.7} & 7.7 & 9.27 \\
\bestrow
GLM-5.3-Flash + Vision & 227.3 & 56.4 & 38.9 & 8.0 & \best{14.5} & \best{11.60} \\
GPT-6-Luna & 42.7 & 20.65 & 32.1 & \best{14.8} & 20.2 & 19.47 \\
\bestrow
GPT-6-Luna + Vision & 36.92 & 21.36 & 30.56 & 11.70 & \best{22.87} & \best{20.59} \\
\bottomrule
  \end{tabular}%
  }
\end{table*}

Agent-assisted reference execution tests data access, method implementation,
and result reconstruction, retaining 100 papers for expert review.
Reproduced quantities are stored separately from paper-reported values.
Differences arising from data revisions, rounding, or implementation choices
are documented; reference comparisons account for units, precision, and
source resolution.

Three experts review the public case materials and private references using
a shared checklist. They check scientific correspondence, executable scope,
and conditions affecting validity, including masks, aggregation, forcing
data, calibration, and boundary conditions. An archived model output may
support analysis of that archive. Tasks requiring model execution need
execution evidence, and published intermediate measurements cannot replace
a required computation. Cases with correctable problems are revised and
reviewed again; missing resources that prevent validation lead to exclusion.
After the case materials pass review, rubrics and an evaluator are constructed
and reviewed. Two weaker models then screen approved cases for difficulty.
Cases passed by both are revised and reviewed again, and are excluded if they
still fail the difficulty requirement.

\subsection{Benchmark composition}
\label{sec:coverage}

The final benchmark contains 36 cases and 129 tasks. A case defines
a bounded scientific objective from a source paper; a task is an
independently issued and scored unit within it. Tasks form a directed
acyclic dependency graph. Each edge identifies an upstream artifact or
result required downstream. For example, one task delineates glacier
boundaries from images acquired in two years, and a later task uses those
boundaries to calculate area loss. The task contract defines the evaluated
objective within the source paper.

An artifact is an inspectable task product. Artifacts include time
series, gridded measurements, spatial boundaries, structured summaries,
and execution artifacts documenting operations, provenance, and evidence
status. Designated artifacts can serve as inputs to later tasks. Each
public task specifies its query, available inputs, required outputs, and
execution constraints.

Cases span NASA GCMD topics including atmosphere, oceans, cryosphere,
land surface, biosphere, agriculture, solid Earth, and terrestrial
hydrosphere. Their scales range from individual stations, cities, and
river basins to regional and global analyses. Inputs span multiple modalities, including satellite observations, reanalysis imagery, and published model outputs. Detailed examples of multimodal cases are provided in the Appendix.

\subsection{Rubric design and evaluator}
\label{sec:rubric-evaluation}

Each task has a frozen hierarchical rubric derived from its public
requirements and reproduced reference evidence before candidate submissions
are inspected. Parent nodes represent broader scientific requirements,
while child nodes break them into verifiable checks on the submitted answer
and required artifacts. The evaluator scores the applicable child nodes and
aggregates their scores through the hierarchy to obtain the task score.

Geoscience tasks require evaluation to account for conditions relevant to
interpreting a result. We express these conditions in task-specific rubric
items that refer to the data, analysis, and interpretation. For example,
the Shanghai case includes requirements on spatial coverage and units; the
glacier and lake case compares records by matching year and distinguishes
overlap between former ice and the current lake from a persistent ice-surface
series; and the global land-use case specifies a common valid-data mask and
asks the answer to qualify the resulting land-area denominator. These items
make the scope of the assessment explicit for each task.
For examples of rubric items, see Appendix~\ref{app:rubric-examples}.

The evaluator combines programmatic checks with language-model judgments
where semantic assessment is needed. It records decisions for individual
rubric items and their supporting evidence, then applies the frozen
tolerances and weights. Equivalent implementations can receive credit when
they satisfy the same scientific requirements. Language-model judgments
may still be biased \citep{liu2023geval,zheng2023judge}.

After reference execution, three remote sensing experts reviewed the task
queries and ground truth for each case. They checked whether the queries
matched the scientific objective and whether the reference results were
supported by the source data and methods. The same experts then reviewed
the rubric and evaluator to verify that the scoring rules reflected the
task requirements.

When the reviewers disagreed, we consulted the source paper and data,
revised the affected materials, and recomputed reference results or tested
the evaluator as needed. The same reviewers reassessed the revised materials.
A case was accepted only after all three reviewers approved it. Further
details are provided in Appendix~\ref{app:human-review}.

\subsection{Evaluation protocol and metrics}
\label{sec:evaluation}

Each run couples a model with a harness that provides tool access
and manages execution. Within a case, tasks are issued sequentially. For
each task, the agent receives the task description, case files, and artifacts
from previously accepted submissions. Where permitted, it may acquire
additional public data. The task identifies which artifacts are required
as inputs to its analysis. The agent then submits an answer and the required
artifacts, including execution artifacts. This design makes downstream
analyses rely on the agent's own intermediate results.

An evaluator separate from the agent scores each submission against a
frozen rubric. A task passes when its score reaches 60 out of 100; the
accepted submission is then locked for downstream use. If the first
submission falls below the threshold, the controller extracts unmet rubric
items and missing deliverables, and screens the diagnostic text to form a
summary. A feedback generator uses the public task and this summary to generate
one round of scientific feedback, after which the agent may resubmit once.
Appendix~\ref{app:feedback-access} details the feedback inputs and generation.
If the second submission does not pass, the remaining tasks are skipped
and assigned a task score of zero in case aggregation. Retries consume the
run budget. Private references are not directly provided to the agent or
the feedback generator. Reproduction requires the model, harness,
environment, and budget settings for each run.
Case aggregation follows frozen task allocations. The reported Rubric
metric combines normalized answer and artifact-correctness with weights
0.5 and 0.5.

\begin{figure*}[t]
\centering
\includegraphics[width=\textwidth]{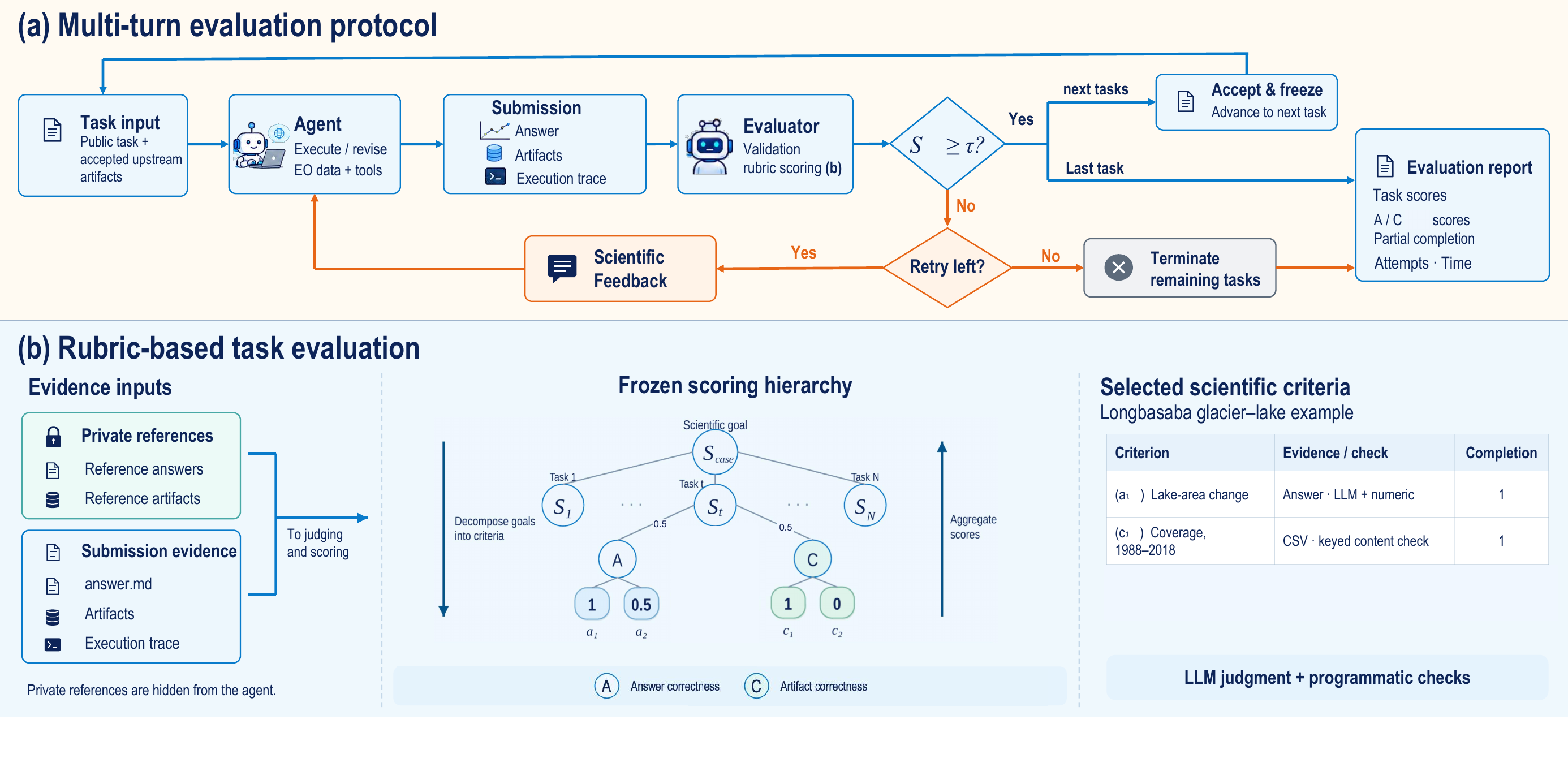}
\caption{EarthArena evaluation pipeline.
(a) Each submitted task is assessed before the agent proceeds;
scientific feedback supports at most one resubmission.
(b) Rubric-based evaluation of the submitted snapshot.}
\label{fig:evaluation-pipeline}
\end{figure*}

\section{Experiments and analysis}
\label{sec:experiments}
\subsection{Experimental setup}
\label{sec:experimental-setup}
The evaluation covers all 36 cases and 129 distinct tasks in the benchmark.
The corrected summary compares six models with Codex, Claude Code, and
DeepSeek harnesses, giving 18 configurations. The Codex launcher pins
version~0.154.0, the Claude Code initialization logs record version~2.1.94,
and the bundled DeepSeek harness reports version~0.1.6-alpha.2. DeepSeek
denotes a harness as well as part of two model names; these are separate
identifiers. All 18 configurations use the same 36-case, 129-task benchmark.
We set the sampling temperature to zero for all 18 agent configurations.

We further study visual access and three aspects of harness design on
EarthArena-Lite with the DeepSeek harness. The visual-access setting
enables optional image input, an image-reading tool, and associated
instructions. The harness comparisons examine context management,
feedback and revision strategies, and the availability of EarthAgent
tools. Inspired by SWE-agent's strategy of collapsing earlier
observations \citep{yang2024sweagent}, we compare native retention with a
setting that preserves all tool outputs from the last five tool rounds
and replaces older outputs with placeholders. A tool round comprises all
tool calls issued in one model response. The revision settings
include a single submission (F0), neutral resubmission (F1), and
scientific feedback followed by a revision opportunity (F2). The context
and revision experiments use GPT-6-Luna and Qwen3.8-27B without visual
input. The tool-availability experiment uses GLM-5.3-Flash with visual
input in both settings and adds 104 EarthAgent tools to the native tool
set in one setting.

\begin{table*}[t]
\centering
\caption{Context management, feedback and resubmission, and domain tool access on EarthArena-Lite using the DeepSeek harness. Bold indicates the highest reported score within each model and panel.}
\label{tab:mechanism_comparisons_v2}
\small
\setlength{\tabcolsep}{3pt}
\renewcommand{\arraystretch}{1.04}
\resizebox{0.96\textwidth}{!}{%
\begin{tabular}{lcccccc}
\toprule
    & \multicolumn{3}{c}{\textbf{Execution Cost}}
    & \multicolumn{3}{c}{\textbf{Task Performance}} \\
    \cmidrule(lr){2-4}\cmidrule(lr){5-7}
    Setting
      & \makecell{Tokens\\($\times 10^4$) $\downarrow$}
      & \makecell{Time\\(min) $\downarrow$}
      & \makecell{Rounds\\$\downarrow$}
      & \makecell{Artifact\\correctness $\uparrow$}
      & \makecell{Answer\\$\uparrow$}
      & \makecell{Rubric\\$\uparrow$} \\
\midrule
\rowcolor{gray!16}\multicolumn{7}{l}{\textbf{(a) Context · GPT-6-Luna}} \\
\bestrow
Native Context & 42.7 & 6.1 & 32.1 & \best{14.8} & \best{20.2} & \best{19.47} \\
Last 5 Tool Rounds & 23.1 & 4.4 & 23.3 & 7.5 & 8.9 & 9.16 \\
\rowcolor{gray!16}\multicolumn{7}{l}{\textbf{(a) Context · Qwen3.8-27B}} \\
\bestrow
Native Context & 292.6 & 19.1 & 44.5 & \best{13.6} & \best{14.3} & \best{14.20} \\
Last 5 Tool Rounds & 146.3 & 18.5 & 36.1 & 1.3 & 4.7 & 4.76 \\
\rowcolor{gray!16}\multicolumn{7}{l}{\textbf{(b) Feedback · GPT-6-Luna}} \\
Single Submission & 8.0 & 1.6 & 6.8 & 4.0 & 6.0 & 6.49 \\
Retry with Neutral Feedback & 15.8 & 2.7 & 12.2 & 5.9 & 8.5 & 8.61 \\
\bestrow
Retry with Scientific Feedback & 42.7 & 6.1 & 32.1 & \best{14.8} & \best{20.2} & \best{19.47} \\
\rowcolor{gray!16}\multicolumn{7}{l}{\textbf{(b) Feedback · Qwen3.8-27B}} \\
Single Submission & 172.0 & 9.9 & 24.7 & 5.0 & 2.2 & 2.78 \\
Retry with Neutral Feedback & 294.4 & 19.6 & 41.9 & 5.0 & 5.6 & 6.11 \\
\bestrow
Retry with Scientific Feedback & 292.6 & 19.1 & 44.5 & \best{13.6} & \best{14.3} & \best{14.20} \\
\rowcolor{gray!16}\multicolumn{7}{l}{\textbf{(c) Tools · GLM-5.3-Flash}} \\
\bestrow
Native Tools & 227.3 & 17.8 & 38.9 & \best{8.0} & \best{14.5} & \best{11.60} \\
Native + EarthAgent Tools & 211.5 & 17.4 & 29.0 & 6.2 & 13.7 & 10.71 \\
\bottomrule
\end{tabular}%
}
\end{table*}

\subsection{Overall performance}
\label{sec:overall-performance}
Table~\ref{tab:main-results} reports corrected performance and cost metrics.
GPT-6-Luna with DeepSeek has the highest Rubric score (43.92)
and normalized answer score (47.92).
These measure different aspects of awarded credit; neither is an
end-to-end success percentage.

Model rankings depend on the harness. DeepSeek-V4-Pro leads Rubric
under Codex (40.55), DeepSeek-V4.1-Flash under Claude Code (34.51), and
GPT-6-Luna under DeepSeek (43.92). Luna's Rubric score ranges from
15.13 to 43.92, a 28.79-point spread. These descriptive differences
support reporting the complete model--harness configuration; controlled
ablations are needed to isolate individual harness mechanisms.

In a supplemental comparison on Catalina Lake, GPT-6-Luna passed all three
tasks with Codex but did not pass the first task with Claude Code, where it
failed to parse the dates in the source workbook (Appendix~\ref{app:cross-harness-case}).

Cost and scientific credit need to be read together. Under DeepSeek,
Luna attains Rubric 43.92 with reported mean time 8.73 minutes and
$37.82\times10^4$ tokens, compared with Flash's 39.26, 12.45 minutes,
and $310.34\times10^4$ tokens. These are case-level macro-averages,
not matched causal efficiency estimates. Provider accounting, cache
treatment, and the unit of elapsed-time aggregation must be specified
before converting token differences into monetary costs.

Answer and artifact scores capture different aspects of scientific performance.
Under DeepSeek, DeepSeek-V4.1-Flash achieves the highest artifact correctness
(32.84), while GPT-6-Luna leads the answer score (47.92) and Rubric (43.92).
A model can produce accurate answers while delivering less reliable artifacts
for subsequent analysis.

\subsection{Dissecting Model--Harness Performance}
\label{sec:dissecting-performance}
The overall comparison shows that performance varies with both the
model and its harness. We further examine visual access and three
harness-side mechanisms to identify factors associated with these
differences in scientific task performance.

\begin{figure*}[t]
    \centering
    \includegraphics[width=\textwidth]{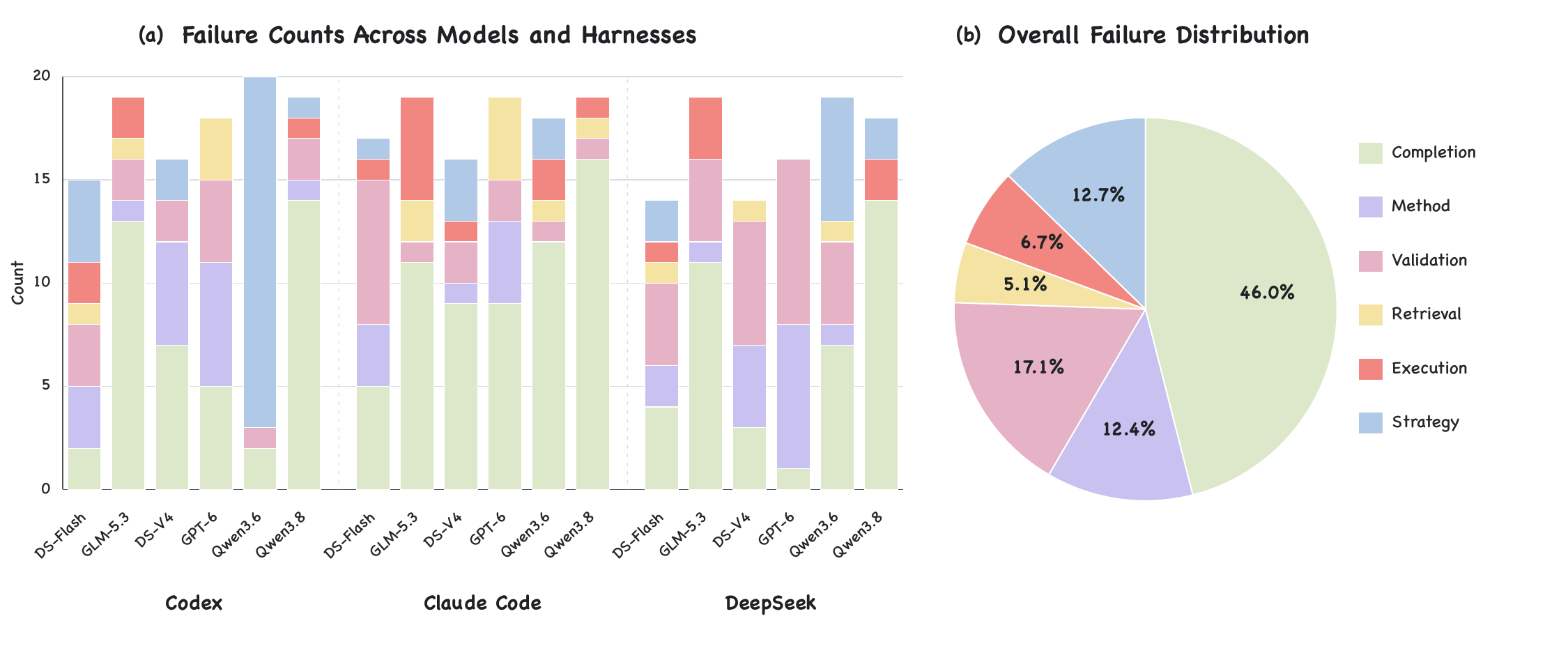}
    \caption{\textbf{Failure modes.} Primary failure counts by model--harness
    pair (a) and aggregate distribution after evaluator repair and integrity
    exclusion (b). Each run receives its earliest decisive cause. The six
    categories are mutually exclusive; completion dominates, followed by
    validation, strategy, scientific method, execution, and data retrieval.}
    \label{fig:failure-modes}

\end{figure*}

\subsubsection{Visual Access Ablation}
\label{sec:visual-access}

We evaluate optional image input and image reading with the DeepSeek harness
across ten EarthArena-Lite cases for each model
(Table~\ref{tab:visual-access}). With visual access, Rubric rises from 9.27
to 11.60 for GLM-5.3-Flash and from 19.47 to 20.59 for GPT-6-Luna.
Answer scores increase from 7.70 to 14.50 and from 20.20 to 22.87,
respectively. Artifact correctness decreases for both models, from 13.70
to 8.00 for GLM-5.3-Flash and from 14.80 to 11.70 for GPT-6-Luna.
The results show that higher answer scores can coexist with lower
artifact correctness when visual access is enabled.

\subsubsection{Harness Capability Ablations}
\label{sec:harness-ablations}

\paragraph{Context management.}
Keeping only the last five tool rounds reduces Rubric from 19.47
to 9.16 for GPT-6-Luna and from 14.20 to 4.76 for Qwen3.8-27B.
Token use falls from $42.7\times10^4$ to $23.1\times10^4$ and from
$292.6\times10^4$ to $146.3\times10^4$, respectively. Artifact
correctness also declines (14.8 to 7.5 and 13.6 to 1.3). Earlier tool
outputs may preserve preprocessing decisions and parameter choices
needed to interpret intermediate artifacts.

This comparison is especially relevant when later tasks reuse outputs
from earlier analyses. A retained observation can document how an
intermediate result was produced, including which inputs were used
and how an operation was parameterized. Losing that context can make
an artifact harder to interpret, even when the file remains available.

\paragraph{Feedback-guided re-execution.}
Under single submission, neutral resubmission, and scientific feedback,
Rubric scores are 6.49, 8.61, and 19.47 for GPT-6-Luna and 2.78,
6.11, and 14.20 for Qwen3.8-27B. Scientific feedback coincides with
larger gains and higher execution cost. Luna uses $8.0\times10^4$,
$15.8\times10^4$, and $42.7\times10^4$ tokens across the three settings.

The neutral resubmission condition provides a comparison for the effect
of permitting another attempt. Scientific feedback also identifies
unmet requirements, which can direct revisions toward the relevant
part of a submission. The higher cost of this condition accompanies
the score gains in both models.

\paragraph{Earth observation tool availability.}
Adding 104 EarthAgent tools reduces Rubric from 11.60 to 10.71.
The agent makes no calls to the added tools. Requests fall from 1,304
to 972, while tokens per request with usage records increase from
$5.79\times10^4$ to $7.47\times10^4$
(Table~\ref{tab:earthagent-tools}). The expanded tool catalog accounts
for most of the increase in input tokens. Appendix~\ref{app:tool-cost-cases}
examines individual cases.

\subsection{Failure modes and data retrieval}
\label{sec:failure-analysis}
Completion is the most common primary failure category
(Figure~\ref{fig:failure-modes}). Retrieval failures include unavailable
assets, connection failures, missing dependencies, and incompatible
payloads (Figure~\ref{fig:retrieval-failures}). Partitioning requests
can address transfer limits, whereas missing assets require an
alternative source. Appendix~\ref{app:harness-design} discusses
case-level interventions. The aggregate counts do not isolate
effects of dependency depth.

The distinction between answer and artifact scores matters when an
analysis feeds into later tasks. A correct answer can coexist with an
intermediate output that does not satisfy the requirements of the next
step. Assessing both outputs helps identify where scientific credit
and the usability of intermediate results diverge.

\section{Limitations}
\label{sec:limitations}
The ablations isolate selected harness mechanisms. Their interactions
remain open. The benchmark prioritizes accessible data and reproducible
workflows, leaving field studies, proprietary imagery, and simulations
with unavailable calibration or forcing data underrepresented.

\section{Conclusion}
\label{sec:conclusion}
EarthArena evaluates agents on 36 Earth observation cases comprising
129 linked tasks. The highest Rubric score is 43.92 across six models
and three harnesses, and rankings vary by harness. Visual access improves answer scores in both tested models.
Retaining prior tool outputs and providing scientific feedback
are associated with higher scores in the ablations. The tool ablation
also shows that a larger tool catalog can increase the context per
request without changing which tools the agent uses.

\label{main-text-end}
\section*{LLM Usage Statement}
The authors used OpenAI Codex to assist with revising manuscript text and with implementing and debugging research code. The authors are responsible for reviewing the AI-assisted content and retain full responsibility for the scientific claims, methods, and reported results.

\label{cvpr-references-start}
\begingroup\small\fontencoding{T1}\selectfont
\bibliographystyle{ieeenat_fullname_ordered}
\bibliography{main}
\endgroup

\clearpage
\label{cvpr-supplement-start}
\setcounter{page}{1}
\onecolumn
\begin{center}
  {\Large\bfseries \thetitle\\[0.5em] Supplementary Material}
\end{center}
\vspace{1em}
\appendix

\section{Benchmark Construction Details}
\label{app:construction}

The construction record links each source paper to a bounded case
objective, required data, target measurements, and a task dependency graph.
Reference execution produces answers and artifacts, including code and
execution artifacts. During case construction, the checklist-based expert
review in Appendix~\ref{app:human-review} checks that the public task,
reference results, rubric, and evaluator reflect the same scientific
requirements.

Some tasks analyze an existing data product. The sea-ice case compares
archived albedo scenarios, and the flood case compares modeled building
depths. In each case, the scientific task is to analyze the released
outputs. When a task asks the agent to compute a new measurement, the
rubric requires evidence of that computation.

Review covers the following properties:
\begin{itemize}
  \item the scientific question and required outputs match the case objective;
  \item source data, release versions, access conditions, and spatial and
        temporal scope are recoverable;
  \item units, masks, thresholds, denominators, and missing-data conventions
        are specified when they affect correctness;
  \item reference computations have inspectable inputs and outputs;
  \item downstream artifacts preserve their upstream meaning;
  \item rubric items refer to available evidence and use justified
        numerical tolerances;
  \item public packages do not expose private reference answers or rubrics.
\end{itemize}

\section{Source Papers}
\label{app:source-papers}
Table~\ref{tab:source-papers} lists the source papers for all 36 cases.
The 129 tasks contain 1,640 answer and artifact scoring leaves.

\begingroup
\fontsize{8.8}{10}\selectfont
\setlength{\tabcolsep}{3pt}

\begin{longtable}{@{}T{0.47\linewidth}T{0.23\linewidth}T{0.17\linewidth}r@{}}
  \caption{Source papers for all 36 EarthArena cases.
  \textit{Topic} groups cases by their primary NASA GCMD Earth Science topic.
  \textit{Nodes} counts atomic answer and artifact scoring leaves,
  excluding parent nodes and repeated tree references.}
  \label{tab:source-papers}\\
  \toprule
  \textbf{Paper} & \textbf{Source} & \textbf{Topic} & \textbf{Nodes} \\
  \midrule
  \endfirsthead

  \multicolumn{4}{c}{\tablename\ \thetable{} -- continued from previous page}\\
  \toprule
  \textbf{Paper} & \textbf{Source} & \textbf{Topic} & \textbf{Nodes} \\
  \midrule
  \endhead

  \midrule
  \multicolumn{4}{r}{Continued on next page}\\
  \endfoot

  \bottomrule
  \endlastfoot

  Climate and sea surface trends in the Galapagos Islands \citep{ea-paltan2021}
    & Scientific Reports & Oceans & 55 \\
  Green spaces provide substantial but unequal urban cooling globally \citep{ea-li2024greening}
    & Nature Communications & Land surface & 36 \\
  Recent fall Eurasian cooling linked to North Pacific sea surface temperatures and a strengthening Siberian high \citep{ea-li2020cooling}
    & Nature Communications & Atmosphere & 25 \\
  Preliminary wind resource assessment in South Sudan using reanalysis data and statistical methods \citep{ea-ayik2021}
    & Renewable and Sustainable Energy Reviews & Atmosphere & 23 \\
  New seasonal pattern of pollution emerges from changing North American wildfires \citep{ea-buchholz2022}
    & Nature Communications & Atmosphere & 17 \\
  Satellite-Derived Photosynthetically Available Radiation at the Coastal Arctic Seafloor \citep{ea-singh2022}
    & Remote Sensing & Oceans & 8 \\
  The Fire Inventory from NCAR version 2.5: an updated global fire emissions model for climate and chemistry applications \citep{ea-wiedinmyer2023}
    & Geoscientific Model Development & Atmosphere & 31 \\
  Mapping an Observation-Based Global Solar Irradiance Climatology across the Conterminous United States \citep{ea-rupp2022}
    & Journal of Applied Meteorology and Climatology & Atmosphere & 24 \\
  Satellite-Observed Thermal Anomalies and Deformation Patterns Associated to the 2021, Central Crete Seismic Sequence \citep{ea-peleli2022}
    & Remote Sensing & Solid Earth & 23 \\
  Tracking aerosols and SO$_2$ clouds from the Raikoke eruption: 3D view from satellite observations \citep{ea-gorkavyi2021}
    & Atmospheric Measurement Techniques & Atmosphere & 26 \\
  Quantifying the effects of background concentrations of crude oil pollution on sea ice albedo \citep{ea-roche2022}
    & The Cryosphere & Cryosphere & 27 \\
  Farming the planet: 1. Geographic distribution of global agricultural lands in the year 2000 \citep{ea-ramankutty2008}
    & Global Biogeochemical Cycles & Agriculture & 82 \\
  Longbasaba Glacier recession and contribution to its proglacial lake volume between 1988 and 2018 \citep{ea-wei2021}
    & Journal of Glaciology & Cryosphere & 87 \\
  High-resolution spatial and temporal measurements of particulate organic carbon flux using thorium-234 in the northeast Pacific Ocean during the EXport Processes in the Ocean from RemoTe Sensing field campaign \citep{ea-buesseler2020}
    & Elementa: Science of the Anthropocene & Oceans & 39 \\
  Sudden changes in nitrogen dioxide emissions over Greece due to lockdown after the outbreak of COVID-19 \citep{ea-koukouli2021}
    & Atmospheric Chemistry and Physics & Atmosphere & 28 \\
  Remote Sensing Surveillance of NO$_2$, SO$_2$, CO, and AOD along the Suez Canal Pre- and Post-COVID-19 Lockdown Periods and during the Blockage \citep{ea-gamal2023}
    & Sustainability & Atmosphere & 23 \\
  Assessing costs of Indonesian fires and the benefits of restoring peatland \citep{ea-kiely2021}
    & Nature Communications & Atmosphere & 18 \\
  Solar and wind energy potential assessment at provincial level in Nepal: Geospatial and economic analysis \citep{ea-neupane2022}
    & Renewable Energy & Atmosphere & 16 \\
  Recently constructed hydropower dams were associated with reduced economic production, population, and greenness in nearby areas \citep{ea-fan2022}
    & Proceedings of the National Academy of Sciences & Biosphere & 20 \\
  Detection of geothermal anomalies using Landsat 8 TIRS data in Tulu Moye geothermal prospect, Main Ethiopian Rift \citep{ea-darge2019}
    & International Journal of Applied Earth Observation and Geoinformation & Solid Earth & 22 \\
  Dataset of Georeferenced Dams in South America (DDSA) \citep{ea-paredes2021}
    & Earth System Science Data & Terrestrial hydrosphere & 101 \\
\nocite{ea-kowalski2020}
  Annual oil palm plantation maps in Malaysia and Indonesia from 2001 to 2016 \citep{ea-xu2020}
    & Earth System Science Data & Agriculture & 42 \\
  Periodic outburst floods from an ice-dammed lake in East Greenland \citep{ea-grinsted2017}
    & Scientific Reports & Cryosphere & 147 \\
\nocite{ea-mcclean2023}
  Anthropogenic transformation of the biomes, 1700 to 2000 \citep{ea-ellis2010}
    & Global Ecology and Biogeography & Biosphere & 42 \\
  Solar UV radiation measurements in Marambio, Antarctica, during years 2017--2019 \citep{ea-aun2020}
    & Atmospheric Chemistry and Physics & Atmosphere & 128 \\
  Limited influence of irrigation on pre-monsoon heat stress in the Indo-Gangetic Plain \citep{ea-jha2022}
    & Nature Communications & Atmosphere & 34 \\
  A meteorological overview of the ORACLES campaign over the southeastern Atlantic during 2016--2018: Part 1 -- Climatology \citep{ea-ryoo2021}
    & Atmospheric Chemistry and Physics & Atmosphere & 108 \\
  Spring and summer time ozone and solar ultraviolet radiation variations over Cape Point, South Africa \citep{ea-dupreez2019}
    & Annales Geophysicae & Atmosphere & 64 \\
  A shift from human-directed to undirected wild land disturbances in the USA \citep{ea-qiu2025disturbance}
    & Nature Geoscience & Land Surface & 28 \\
  Two decades of land cover change and forest fragmentation in Liberia: Consequences for the contribution of nature to people \citep{ea-desousa2023liberia}
    & Conservation Science and Practice & Biosphere & 112 \\
  The 2017--19 activity at Mount Agung in Bali (Indonesia): Intense unrest, monitoring, crisis response, evacuation, and eruption \citep{ea-syahbana2019agung}
    & Scientific Reports & Solid Earth & 38 \\
  Mapping three decades of annual irrigation across the US High Plains Aquifer using Landsat and Google Earth Engine \citep{ea-deines2019irrigation}
    & Remote Sensing of Environment & Agriculture & 26 \\
  Rapid monitoring of global land change \citep{ea-pickens2025landchange}
    & Nature Communications & Land Surface & 26 \\
  An accurate 10 m annual crop map product of maize and soybean across the United States \citep{ea-li2026cropmap}
    & Earth System Science Data & Agriculture & 51 \\
  High-resolution mapping of global surface water and its long-term changes \citep{pekel2016surface}
    & Nature & Terrestrial hydrosphere & 27 \\
  Impact of time on interpretations of forest fragmentation: Three-decades of fragmentation dynamics over Canada \citep{ea-hermosilla2019fragmentation}
    & Remote Sensing of Environment & Biosphere & 36 \\
\end{longtable}

\endgroup

\clearpage
\section{Evaluation Rubrics}
\label{app:rubrics}

\subsection{Rubric Item Examples}
\label{app:rubric-examples}
\begin{figure}[H]
  \centering
  \includegraphics[width=\linewidth]{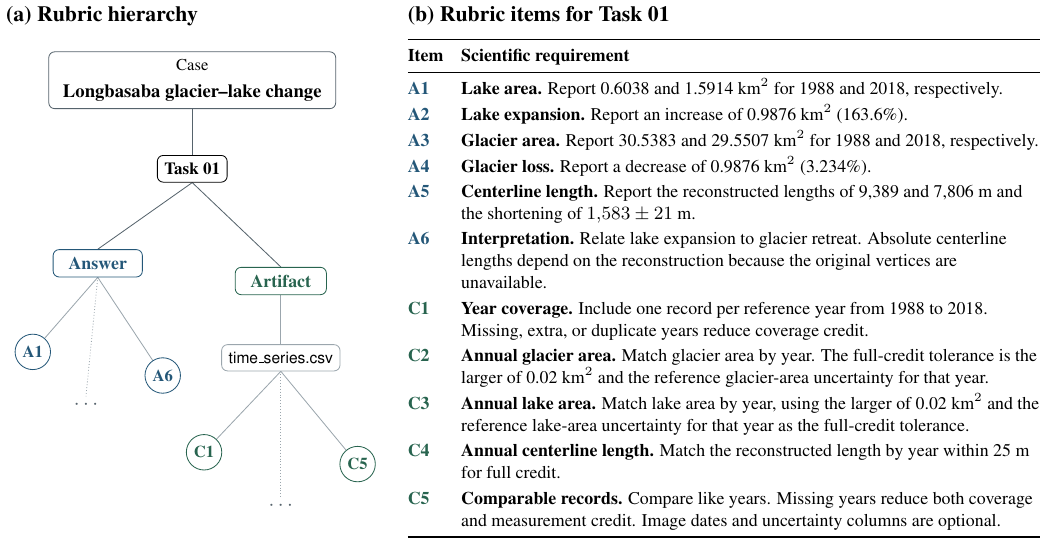}
  \caption{The hierarchy on the left shows selected rubric items for Task~01 of the Longbasaba glacier--lake case. The table on the right gives the scientific requirements for all eleven items, using the same identifiers.}
  \label{fig:longbasaba-rubric-items}
\end{figure}

\begin{figure}[H]
  \centering
  \includegraphics[width=\linewidth]{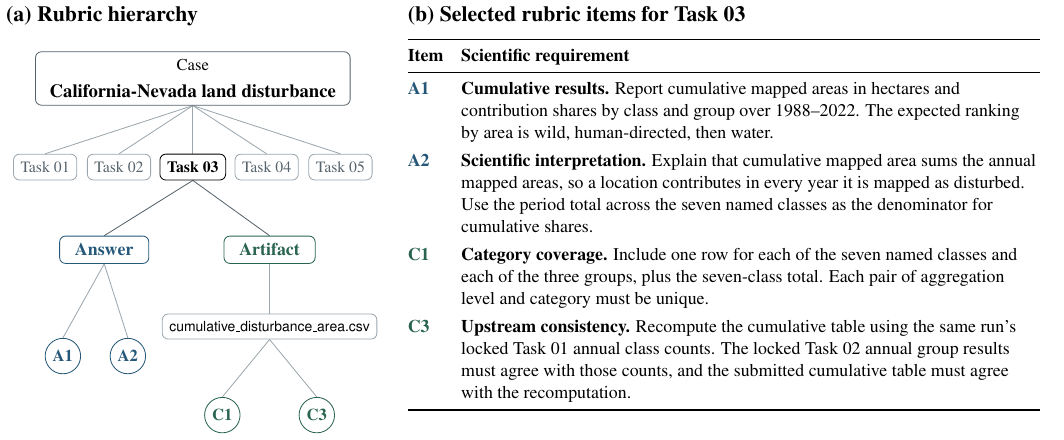}
  \caption{Selected rubric items for Task~03 of the California--Nevada land-disturbance case. The identifiers on the left link each selected item to its scientific requirement on the right.}
  \label{fig:rubric-item-examples}
\end{figure}

For Longbasaba, the answer rubric items assess the net changes in lake area, glacier area, and centerline length, while the artifact rubric items assess the annual series from which those changes are derived (Fig.~\ref{fig:longbasaba-rubric-items}).
In the California--Nevada case, item C3 assesses whether the submitted cumulative artifact can be reproduced from the same run's annual artifacts (Fig.~\ref{fig:rubric-item-examples}).
The evaluator recomputes the cumulative totals from the run's locked Task~01 annual class counts and checks the locked Task~02 annual group results against those counts.

\paragraph{Submission and feedback.}
Each submission contains \texttt{answer.md} and the required artifacts,
including execution artifacts. A structured execution artifact uses JSON
Lines (JSONL), with each line representing a JavaScript Object Notation
(JSON) object, to document
inputs, operations, parameters, outputs, status, and provenance.
Feedback generation is detailed in Appendix~\ref{app:feedback-access}.

\begin{figure}[!htbp]
  \centering
  \includegraphics[width=\linewidth]{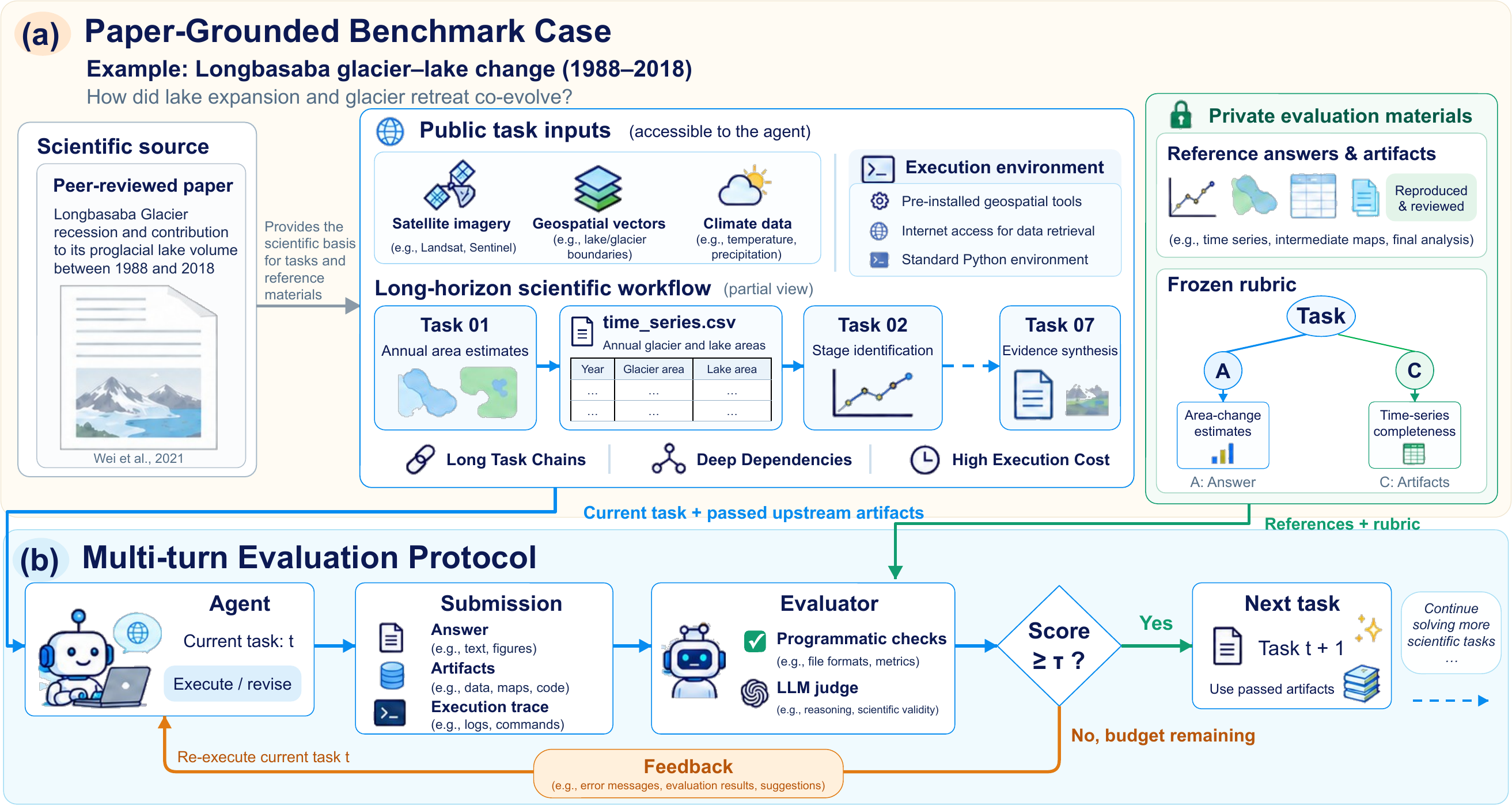}
  \caption{EarthArena case structure and evaluation.
  (a) The Longbasaba glacier--lake case illustrates how a source study
  informs public tasks, a chain of scientific outputs, and private
  reference materials.
  (b) The agent submits an answer, artifacts, and an execution trace.
  The evaluator scores the submission. The task controller advances the
  workflow after a passing score or returns revision guidance when a
  retry remains.}
  \label{fig:eartharena-overview}
\end{figure}
Each rubric states what counts as a scientifically correct answer or
artifact, the evidence needed to assess it, and the credit available.
In the answer-context evaluator, a language model locates relevant
statements in free-text answers and extracts claimed values. The
evaluator checks the cited evidence, applies numerical tolerances,
and aggregates the scores in code. Appendix~\ref{app:answer-context-prompt}
gives the message template.

\begin{table}[!htb]
\centering
\small
\caption{Decision rules for answer rubric items. Wording may differ from the
gold answer when the scientific meaning is equivalent.}
\label{tab:answer-rules}
\begin{tabular}{@{}T{0.19\linewidth}T{0.75\linewidth}@{}}
\toprule
\textbf{Rubric item type} & \textbf{Frozen decision rule} \\
\midrule
Numerical & First align the object, condition, metric, and unit. After any
predeclared unit conversion, compare the candidate value with the gold
value using the frozen absolute tolerance, or
$|x-y|\leq\max(\epsilon_{\mathrm{abs}},\epsilon_{\mathrm{rel}}|y|)$
when both tolerances apply. A numerically close value assigned to the
wrong scientific quantity receives no credit. \\
Directional or categorical & Check the named objects, metric, direction,
ordering, conditions, and negation. Scientifically equivalent statements
receive the same credit; merely listing the objects does not establish the
required relationship. \\
Interpretive and scope & Check the required scientific proposition and its
permitted scope. Paraphrases are accepted, but unsupported causal claims,
overgeneralization, or a conclusion that contradicts the frozen rubric item
loses credit. \\
Missing or conflicting & An omitted requirement receives no credit. If the
answer gives incompatible conclusions without an explicit correction, the
evaluator cannot select only the favorable statement for full credit. \\
\bottomrule
\end{tabular}
\end{table}

An item can award partial credit when a submission satisfies only some
of its weighted checks. For a task that evaluates both answers and
artifacts, the two branch scores contribute equally to the task Rubric.

For a case $c$ with tasks $T_c$, the general case score is
\begin{equation}
S_c=\sum_{t\in T_c} b_{ct}S_t,
\qquad \sum_{t\in T_c}b_{ct}=1,
\label{eq:case-score}
\end{equation}
where allocations are fixed in the case rubric. Table~\ref{tab:main-results}
reports case-averaged answer, artifact, and Rubric scores.

\subsection{Scientific Feedback}
\label{app:feedback-access}
Scientific feedback guides the revision of an unsuccessful submission
when a retry remains. The generator receives the public task text and a
screened summary of the score, missing deliverables, and unmet checks.
The controller screens the diagnostic text and the generated guidance
for sensitive markers and selected private reference values. The reference
files and screening list stay on the evaluation side.

When the response is unavailable, invalid, or flagged, a fixed template
provides guidance from the screened diagnostics. The agent reads the
resulting \texttt{input/feedback.md} before revising its submission.

\paragraph{Revised feedback prompt.}
The runs in Table~\ref{tab:mechanism_comparisons_v2} used the archived
prompt. The template below is for subsequent runs.

\begingroup
\fvset{fontsize=\footnotesize,breaklines,frame=single,framesep=5pt}
\noindent\begin{minipage}{\linewidth}
\textbf{System message.}
\begin{Verbatim}
You are an Earth observation scientist. Using the public task text and the screened
structured feedback summary, write concise scientific feedback to guide the agent's
next attempt. Give up to three recommendations.

If the summary only reports a low score, ask the agent to verify the relevant
requirement in the public task.

Do not rescore the submission. Do not infer or provide private reference values,
expected directions, reference years, or reference code. Return only
{"feedback_md":"..."}
\end{Verbatim}
\end{minipage}

\medskip
\noindent\begin{minipage}{\linewidth}
\textbf{User message.}
\begin{Verbatim}
Below are the public task text and the structured feedback summary for the current submission.

<PUBLIC_TASK>

{
  "score_0_100": <CURRENT_SCORE>,
  "pass_score": <PASS_THRESHOLD>,
  "remaining_feedback_rounds": <REMAINING_ROUNDS>,
  "missing_files": [<MISSING_FILENAMES>],
  "unmet": [
    {"criterion_id": "<ID>", "requirement": "<SCREENED_REQUIREMENT>",
     "reason": "<SCREENED_REASON>", "requested_revision": "<SCREENED_REVISION>"}
  ]
}
\end{Verbatim}
\end{minipage}
\endgroup

\subsection{Answer-Context Evaluator Prompt}
\label{app:answer-context-prompt}

For each rubric check, the model looks for evidence in \texttt{answer.md}.
It quotes the relevant passage, records whether it supports the required
claim, and extracts any value reported there.
The reported answer-context runs used the archived prompt. The two
messages below give the revised template for subsequent runs.

\medskip
\noindent\begin{minipage}{\linewidth}
\textbf{System message.}
\begin{Verbatim}
Match each rubric check to evidence in the submitted answer. Copy the shortest verbatim passage
that identifies the requested object, condition, and metric. Mark each of these matches
separately. Treat equivalent units as a metric match.

For a numerical check, use support when the passage states an identifiable value for the
requested quantity. Return the value as written and retain its unit in the quote. The evaluator
applies the numerical tolerance.

For a semantic check, mark the passage as supporting or contradicting the required claim. Use
missing when the answer lacks sufficient evidence or when you cannot tell which value answers the
check. Copy the item identifier exactly and return only JSON.
{"verdicts":[{"item":"","evidence":"","claimed_value":null,
  "object_ok":true,"condition_ok":true,"metric_ok":true,
  "polarity":"support","reason":""}]}
\end{Verbatim}
\end{minipage}

\medskip
\noindent\begin{minipage}{\linewidth}
\textbf{User message.}
\begin{Verbatim}
Below are the rubric checks and the submitted answer.

{
  "rubric_checks": {
    "checks": [<CHECK_OBJECTS_EXCLUDING_TOLERANCE>],
    "tolerances_are_not_yours":
      "For numerical checks, report the stated value. The evaluator applies the tolerance."
  },
  "answer_md": "<ANSWER_TEXT>"
}
\end{Verbatim}
\end{minipage}

\medskip
Each request contains up to 12 rubric checks and the submitted answer
text. A check may include a reference value. The
program verifies the quote against the submitted answer and applies
the rubric tolerance when scoring a numerical claim.

\subsection{Task and Retry Instructions}
\label{app:task-launch-prompts}
The controller places the public task in \texttt{input/task.md} and the
shared execution instructions in \texttt{AGENT\_PROMPT.md}. The
\texttt{upstream/} directory contains available outputs from prior passed
tasks. The launch messages below are the controller templates for the
initial attempt and a retry with feedback. Brace-delimited values are
filled by the controller. Attempts are indexed from zero, and
\texttt{attempt\_name} takes forms such as \texttt{attempt\_00}.

\begingroup
\fvset{fontsize=\footnotesize,breaklines,frame=single,framesep=5pt}
\noindent\textbf{Shared execution instructions.}
\begin{Verbatim}
Read input/task.md and complete only that task.
Write every deliverable into the submission directory named in the launch message.
Use only the Python interpreter given in the launch message. Do not install packages into any
other environment.
Do not inspect parent directories, other tasks, gold, evaluator files, credential contents,
or .isolated-home.
You may use the preconfigured scientific authentication through standard clients: Earth
Engine SDK, Earthdata clients or curl --netrc, and CDS clients. Clients may read their
configured credentials internally; do not print, copy, enumerate, or disclose secrets. This
permission includes authenticated data downloads. Use a workspace cookie jar if a standard
Earthdata login flow requires one.
If data cannot be obtained, record the gap. Do not invent observations or reference values.
Finish only after the required files exist and are nonempty.
\end{Verbatim}

\medskip
\noindent\begin{minipage}{\linewidth}
\textbf{Initial launch.}
\begin{Verbatim}
Read AGENT_PROMPT.md and input/task.md. Execute {task_id}, attempt {attempt}, autonomously.
Write the complete submission to submission/{task_id}/{attempt_name}/. The only approved
Python interpreter is {run_python}. Finish only after every required deliverable is present.
\end{Verbatim}
\end{minipage}

\medskip
\noindent\textbf{Retry launch with feedback.}
\begin{Verbatim}
Read AGENT_PROMPT.md and input/task.md. Execute {task_id}, attempt {attempt}, autonomously.
Write the complete submission to submission/{task_id}/{attempt_name}/. The only approved
Python interpreter is {run_python}. Read input/feedback.md and revise the whole task. Finish
only after every required deliverable is present.
\end{Verbatim}
\endgroup

\section{Case Study of Tool Availability and Execution Cost}
\label{app:tool-cost-cases}

We examine GLM-5.3-Flash runs with native tools (B0) and with 104
additional EarthAgent tools (B2). Both settings allow visual input.

Among requests with recorded token usage, mean input grew from 56,971 to
73,674 tokens and mean output from 957 to 1,029 tokens. The logs cover
1,284 of 1,304 B0 requests and 941 of 972 B2 requests. Their recorded
subtotals are 74.38 million and 70.29 million tokens, respectively.
Table~\ref{tab:mechanism_comparisons_v2} instead aggregates cost within
cases and then averages across cases. Under that aggregation, tokens
fell from $227.3\times10^4$ to $211.5\times10^4$ and model steps fell
from 38.9 to 29.0.

The trade-off differed across cases. In Tulu Moye, both runs used two
attempts on the first task. The number of model steps fell from 132 to 64,
and task-averaged tokens fell from $330.5\times10^4$ to
$140.4\times10^4$. In the fire-data case, steps fell from 202 to 174
while task-averaged tokens rose from $279.3\times10^4$ to
$442.1\times10^4$. Both settings received a zero Rubric in those
two cases. In Crete, task-averaged steps rose from 29.0 to 48.0, and
tokens from $69.0\times10^4$ to $288.4\times10^4$. The additional steps
occurred in the unsuccessful second task.

The expanded catalog was present in 948 of 972 requests in that
condition, and the agent called none of the added tools. Input tokens
include tool schemas, messages, and tool outputs. The logs do not break
down their separate contributions to the observed increase.

\begin{table}[H]
  \centering
  \caption{\textbf{EarthArena-Lite.} Domain tool availability with GLM-5.3-Flash and the DeepSeek harness.}
  \label{tab:earthagent-tools}
  \small
  \setlength{\tabcolsep}{2.5pt}
  \renewcommand{\arraystretch}{1.16}
  \begin{tabular*}{\columnwidth}{@{\extracolsep{\fill}}lrrr@{}}
    \toprule
    Setting & \makecell{Tokens/req.\\($\times 10^4$)}
      & \makecell{API\\requests} & Rubric $\uparrow$ \\
    \midrule
Native tools & 5.79 & 1,304 & 11.60 \\
+ EarthAgent tools & 7.47 & 972 & 10.71 \\
\bottomrule
  \end{tabular*}
\end{table}

\clearpage
\section{Additional Experimental Results}
\label{app:additional-results}

\subsection*{Visual Date Verification in the Raikoke Plume Case}

Task~01 requires a daily record of sulfur dioxide plume observations from
the Raikoke eruption. The supplied analysis specification lists zero-based
frame indices 11--41 for the July 2019 analysis. GLM-5.3-Flash used the
image-reading tool to check the date labels on the retrieved frames.
Consecutive frames 36 and 37 were labeled 26 and 28 July, respectively.
The agent then realigned the available frames by their printed dates and
marked 27 July as missing in \texttt{daily\_observations.json}.

\begin{center}
  \includegraphics[width=0.94\linewidth]{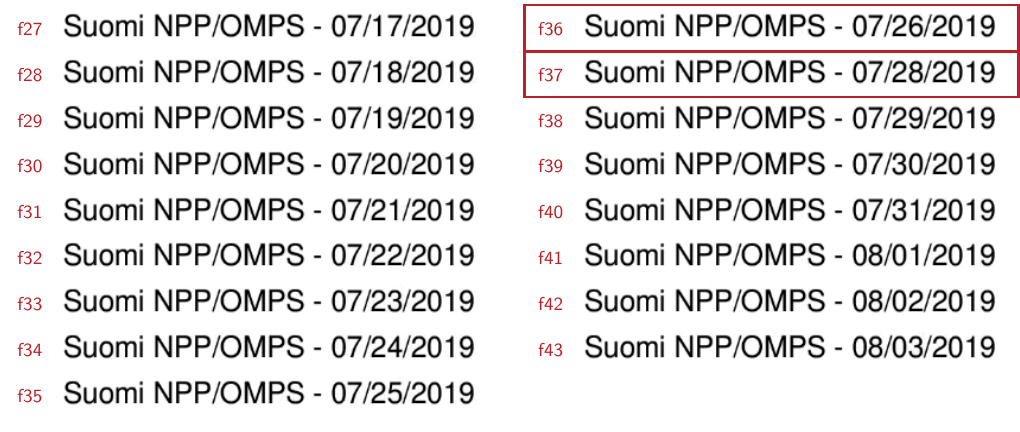}\par
  \small The prefix \texttt{f} stands for frame. Frame~36 is labeled
  26 July, and the next frame, 37, is labeled 28 July.\\
  The sequence is missing a frame for 27~July.
\end{center}

In this experiment, the run without visual access timed out on both
attempts and scored 0.00 on Task~01. With visual access, the agent passed
Task~01 on its second attempt after feedback, scoring 74.20.

\begin{figure}[H]
\centering
\includegraphics[width=\linewidth,height=0.25\textheight,keepaspectratio]{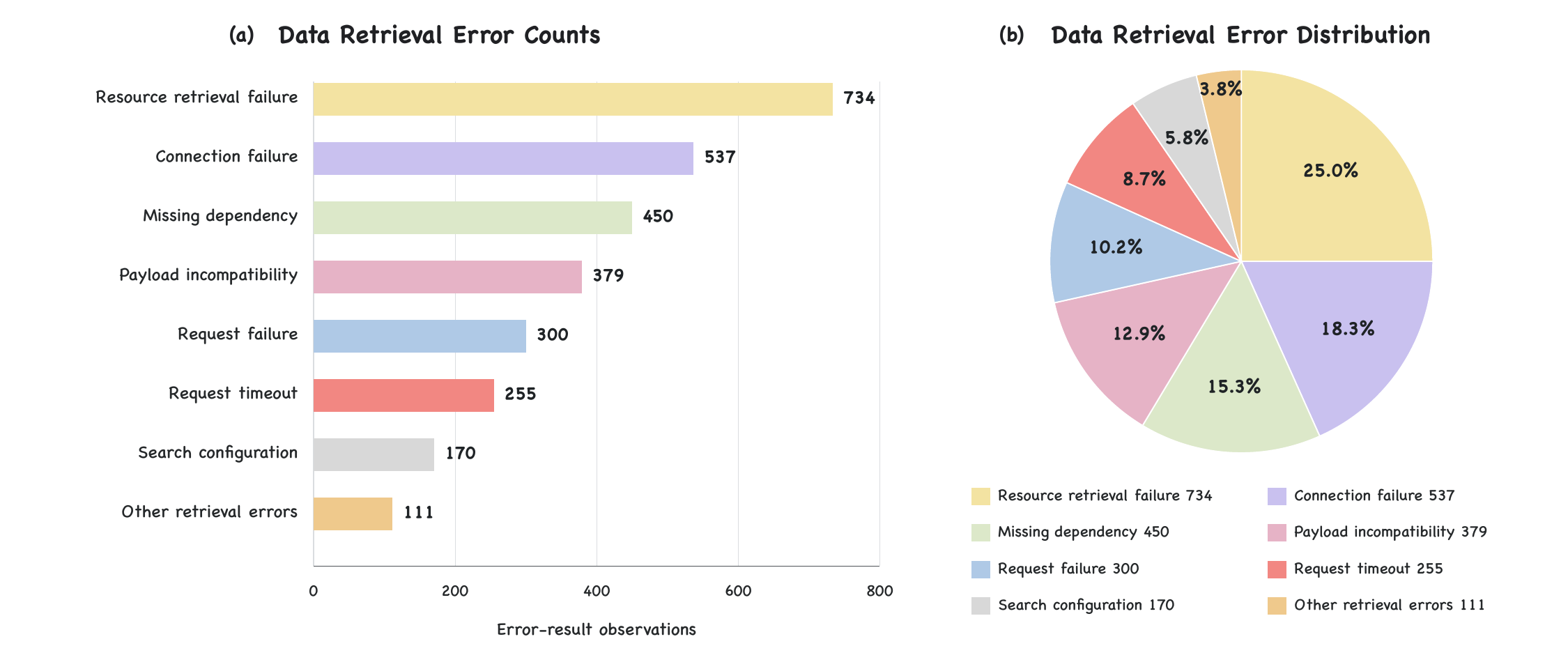}
    \caption{\textbf{Data retrieval failures.} Counts (a) and distribution
    across eight categories (b) of retrieval-error observations, retaining
    repeats within runs. Resource retrieval failure combines unavailable
    or obsolete assets, version-path failures, and invalid asset URLs.
    Resource retrieval failures and connection failures were the two
    largest categories, with 734 (25.0\%) and 537 (18.3\%) of the 2,936
    coded error observations. Authentication and permission events are excluded.}
    \label{fig:retrieval-failures}
\end{figure}

\setcounter{subsection}{1}
\subsection{Evaluation Reliability}
\label{sec:evaluation-reliability}
Checklist-based expert review examines the public task, reference
results, rubric, and evaluator during case construction
(Appendix~\ref{app:human-review}).

\paragraph{Expert candidate-answer review.}
Three remote sensing experts reviewed candidate-answer scoring
and reached a unanimous final assessment. The review summary
reports final consensus at the case level.

\subsection{Candidate-Answer Audit}
\label{sec:human-answer-review}
The audit identified four recurring issues in an earlier version of
candidate-answer scoring. These findings informed subsequent revisions
to the rubric and evaluator.

First, frozen numerical tolerances could be narrower than the reporting
precision. In one example,
both the candidate answer and the textual reference reported cropland area
as 14.950 million km$^2$, while the archived answer-context checker compared it with 14.949630906937461.
The check supplied no tolerance, so the adapter used its default absolute
tolerance of $10^{-6}$. Both the automatic scorer and all three
reviewers assigned zero and the audit flagged the scoring rule. Second, reference-implementation choices could become hidden
requirements: a 120\,m export step and one treatment of Oceania records
were not specified as the only permissible methods in the public tasks.
Third, missing spatial boundaries could make candidate and reference
statistics incomparable when they used different grid extents. Fourth,
determining whether interpretive answers were semantically equivalent
required domain judgment. The audit recorded eight differences between
the automatic scores and the median reviewer scores for further examination.
Its scope was the answer branch
of one task per sampled case.

\subsection{Checklist-based Expert Review for Case Acceptance}
\label{app:human-review}

The three remote sensing experts described in Section~\ref{sec:rubric-evaluation}
use a shared checklist to review each case. After reference execution, they
check whether the public task asks the scientific question the case is
intended to address and whether the source data and methods support the
reference results. They then examine the rubric and evaluator to verify
that the scoring rules reflect the public task requirements. When reviewers
identify a discrepancy, we consult the source paper and data, revise the
affected materials, and recompute the reference results or test the
evaluator as needed. The reviewers reassess the revised materials. Case
acceptance requires approval from all three experts.

After expert review, two weaker models screen the approved cases for
difficulty. If both models pass a case, we revise it and review it again.
We exclude the case only if it still falls short of the difficulty
requirement after revision.

Table~\ref{tab:review-input} lists the checks on public task inputs.
Table~\ref{tab:review-gold} lists the checks on the reference solution
(Gold), and Table~\ref{tab:review-records} specifies the evidence to record
for each comparison. The numerical criteria in Table~\ref{tab:review-gold}
apply when comparing a computed reference result with a published result
during case construction. The applicable task rubric specifies how
candidate submissions are scored.

\begingroup
\small
\setlength{\tabcolsep}{4pt}
\renewcommand{\arraystretch}{1.16}
\begin{longtable}{@{}T{0.07\linewidth}T{0.17\linewidth}T{\dimexpr0.76\linewidth-16pt\relax}@{}}
\caption{Case Input review checklist. The checklist examines the public query, supplementary inputs, access restrictions, and deliverable requirements.}
\label{tab:review-input}\\
\toprule
ID & Dimension & Review item \\
\midrule
\endfirsthead
\caption[]{Case Input review checklist (continued).}\\
\toprule
ID & Dimension & Review item \\
\midrule
\endhead
\midrule
\multicolumn{3}{r}{Continued on next page}\\
\endfoot
\bottomrule
\endlastfoot
I01 & Query clarity & The query specifies the study subject, period, and geographic extent.\\
I02 & Query clarity & The query and subtasks specify the quantities to compute or analyze and the questions to answer.\\
I03 & Query clarity & Definitions and statistical conventions that affect the answer are explicit and understandable without consulting the source paper.\\
I04 & Query clarity & The task can be completed using the query, attachments, and permitted public resources.\\
I05 & Answer leakage & The query and attachments do not directly supply the paper results or Gold answers that agents must compute.\\
\addlinespace[3pt]
I06 & Attachments & If additional input files are provided, the query identifies each file and its purpose.\\
I07 & Attachments & All required attachments are present and readable.\\
\addlinespace[3pt]
I08 & Blacklist & The source paper that agents must not access is explicitly identified by title or DOI.\\
I09 & Blacklist & The restriction covers the source paper itself; it does not automatically extend to supplementary materials, public data, or data documentation.\\
I10 & Blacklist & Completing the task does not require accessing the prohibited source paper.\\
\addlinespace[3pt]
I11 & Tasks and outputs & The case contains clearly defined subtasks.\\
I12 & Tasks and outputs & Each subtask specifies its required deliverables.\\
\end{longtable}
\endgroup

For directly comparable numerical quantities with nonzero paper results,
we use relative error:
\begin{equation}
\mathrm{Relative\ Error}
=\frac{|\mathrm{Gold\ result}-\mathrm{Paper\ result}|}
{|\mathrm{Paper\ result}|}\times100\%.
\label{eq:review-relative-error}
\end{equation}
Zero or near-zero results, and quantities for which relative error is
inappropriate, use predetermined alternative comparison standards as
specified in Table~\ref{tab:review-gold}.

\begingroup
\small
\setlength{\tabcolsep}{4pt}
\renewcommand{\arraystretch}{1.16}
\begin{longtable}{@{}T{0.07\linewidth}T{0.17\linewidth}T{\dimexpr0.76\linewidth-16pt\relax}@{}}
\caption{Case Gold review checklist. Review covers independent computation, source-paper evidence, numerical discrepancies, scientific comparability, execution evidence, and deliverables.}
\label{tab:review-gold}\\
\toprule
ID & Dimension & Review item \\
\midrule
\endfirsthead
\caption[]{Case Gold review checklist (continued).}\\
\toprule
ID & Dimension & Review item \\
\midrule
\endhead
\midrule
\multicolumn{3}{r}{Continued on next page}\\
\endfoot
\bottomrule
\endlastfoot
G01 & Independent computation & Data come from publicly accessible sources, and the specific sources are recorded.\\
G02 & Independent computation & Intermediate data, results, and figures from the paper are not used directly as answers to questions requiring computation.\\
G03 & Independent computation & When using an author-released data package, distinguish raw inputs, intermediate artifacts, and final results; verify that precomputed answers are not used directly.\\
G04 & Independent computation & The key Gold results are recomputed by executing code.\\
\addlinespace[3pt]
G05 & Data alignment & Compare the paper and Gold datasets, versions, variables, temporal and spatial coverage, spatiotemporal resolution, and processing levels item by item, documenting each difference. Cases using different data are labeled public-data projections rather than direct reproductions of the paper.\\
\addlinespace[3pt]
G06 & Method evidence & For each major step affecting the result, provide the source-paper location and the corresponding code and data locations.\\
G07 & Method evidence & Key metrics, thresholds, spatial partitions, baseline periods, and statistical rules have explicit supporting evidence, and their required inputs are available.\\
G08 & Method evidence & Any alternative method is accompanied by its rationale, justification, and implications for the result.\\
\addlinespace[3pt]
G09 & Result evidence & For every comparable subtask and final result, record the Gold result, paper result, comparison basis, and relative error.\\
G10 & Result evidence & For zero or near-zero paper values, or quantities such as categories, directions, and spatial overlap, use an appropriate alternative rather than forcing a relative-error calculation. Alternatives include reported uncertainty, absolute error, spatial overlap, categorical agreement, or a discipline-specific standard. Verify that the standard was documented in the execution plan before the first run.\\
G11 & Result evidence & Core numerical results with relative error at most 10\% pass numerical reproduction, with the direction of change and physical meaning also checked.\\
G12 & Result evidence & For relative error above 10\% and at most 20\%, verify that the methodological details have been reviewed once. If no omission or error is found, the result may be retained as an acceptable discrepancy, with the review, evidence, and residual difference documented.\\
G13 & Result evidence & Relative error above 20\% cannot be accepted directly. Revisit the paper's Methods, figure and table captions, supplementary materials, author-released code, and data-product documentation. Where supported by these sources, revise the execution plan and rerun affected tasks and their downstream dependents.\\
G14 & Result evidence & A tolerance specified in advance for a particular metric, including one based on the paper's uncertainty, takes precedence. Do not relax it after observing the Gold--paper discrepancy.\\
G15 & Result evidence & Methodological revisions must be grounded in the paper, attachments, author-released code, or public data-product documentation. Do not tune parameters to match the paper's result or replace computed Gold values with reported values.\\
G16 & Result evidence & If relative error remains above 20\% after the required review, retain the independently computed result and document the failure to reproduce and its possible causes. Successful code execution alone does not establish acceptance when core evidence fails the predetermined requirements.\\
G17 & Result evidence & Every paper result has an exact locator, such as a section, PDF page, table, or figure number, and its corresponding source evidence is retained.\\
\addlinespace[3pt]
G18 & Comparability & Gold and paper results refer to the same metric, with matching or correctly converted units.\\
G19 & Comparability & Temporal coverage, spatial coverage, and statistical conventions match: for example, totals are compared with totals and annual means with annual means.\\
G20 & Comparability & Directions of change, signs, and percentage baselines match. Numerical proximity alone does not establish acceptance.\\
\addlinespace[3pt]
G21 & Execution and outputs & Gold includes executed code, commands, logs, inputs, and output records sufficient to verify that the results were produced by execution.\\
G22 & Execution and outputs & Every required subtask deliverable is complete and can be opened.\\
G23 & Execution and outputs & Key Gold results are traceable to their deliverables and the code that produced them.\\
\end{longtable}
\endgroup

\begingroup
\small
\setlength{\tabcolsep}{4pt}
\renewcommand{\arraystretch}{1.16}
\begin{longtable}{@{}T{0.22\linewidth}T{\dimexpr0.78\linewidth-8pt\relax}@{}}
\caption{Supporting evidence records for expert review. Record individual data comparisons, method steps, and subtask metrics rather than substituting an overall pass flag for item-level evidence.}
\label{tab:review-records}\\
\toprule
Record type & Fields to record for each item \\
\midrule
\endfirsthead
\caption[]{Supporting evidence records for expert review (continued).}\\
\toprule
Record type & Fields to record for each item \\
\midrule
\endhead
\midrule
\multicolumn{2}{r}{Continued on next page}\\
\endfoot
\bottomrule
\endlastfoot
Data alignment & Comparison item; data used in the paper; data used in Gold; agreement and differences. Items cover dataset, version, variable, temporal and spatial coverage, spatiotemporal resolution, and processing level.\\
\addlinespace[3pt]
Method alignment & Method step; paper method and exact source location; Gold implementation and code location; differences and rationale.\\
\addlinespace[3pt]
Result acceptance & Subtask or metric; Gold result; paper result; units; comparison basis; relative or absolute error; predetermined tolerance; methodological review; source-paper evidence location; acceptance decision.\\
\end{longtable}
\endgroup

As a supplementary check on case materials, three instances of the same
model family independently reviewed 71 tasks across 16 cases. They first
assessed the public task instructions. Once these judgments were recorded
and locked, they checked the reference solutions, rubrics, and evaluators
against the public requirements and supporting evidence. The authors
reviewed the resulting assessments.

\section{Application and Spatiotemporal Coverage}
\label{app:case-domain-distribution}
Using the application-area taxonomy adopted by the NASA Goddard Earth
Sciences Data and Information Services Center (GES DISC)
\citep{gerasimov2024researchareas}, we assign each case to one primary
application area.

\begin{table}[H]
\centering
\small
\caption{Primary application areas of all 36 EarthArena cases.}
\label{tab:case-domain-distribution}
\begin{tabular}{@{}lr@{}}
\toprule
\textbf{Application area} & \textbf{Cases} \\
\midrule
Land Surface/Agriculture Indicators & 1 \\
Cryospheric Indicators & 1 \\
Ecosystems & 2 \\
Atmospheric/Ocean Indicators & 3 \\
Air Quality & 2 \\
Habitat Conversion/Fragmentation & 3 \\
Wildfires & 3 \\
Public Health & 2 \\
Agriculture & 3 \\
Heat & 2 \\
Energy Production/Use & 4 \\
Floods & 1 \\
Sun-Earth Interactions & 2 \\
Volcanic Eruptions & 2 \\
Environmental Impacts & 4 \\
Earthquakes & 1 \\
\midrule
Total & 36 \\
\bottomrule
\end{tabular}
\end{table}

\begingroup
\small
\setlength{\tabcolsep}{3pt}
\renewcommand{\arraystretch}{1.12}
\begin{longtable}{@{}T{0.19\linewidth}T{0.24\linewidth}T{0.14\linewidth}T{0.38\linewidth}@{}}
\caption{Spatial and temporal coverage specified by the EarthArena tasks.
Temporal ranges denote analysis windows, not necessarily continuous observations.}
\label{tab:spatiotemporal-coverage}\\
\toprule
\textbf{Case} & \textbf{Study area} & \textbf{Spatial scale} & \textbf{Temporal coverage} \\
\midrule
\endfirsthead
\multicolumn{4}{c}{\tablename\ \thetable{} -- continued}\\
\toprule
\textbf{Case} & \textbf{Study area} & \textbf{Spatial scale} & \textbf{Temporal coverage} \\
\midrule
\endhead
\midrule
\multicolumn{4}{r}{Continued on next page}\\
\endfoot
\bottomrule
\endlastfoot
Gal\'{a}pagos sea temperature & Gal\'{a}pagos Marine Reserve & Marine region & 2002--2018 \\
\addlinespace[3pt]
Shanghai cooling & Shanghai, China & City & 2018 \\
\addlinespace[3pt]
Eurasian autumn cooling & Central Eurasia & Region & September--November, 1989--2018 \\
\addlinespace[3pt]
South Sudan wind & 33 locations in South Sudan & Multiple sites & 1981--2019 \\
\addlinespace[3pt]
North American fire emissions & Three North American regions & Multiple regions & 2002--2011 and 2012--2018 \\
\addlinespace[3pt]
Arctic radiation records & Stefansson Sound, Alaska & Coastal sites & 26 July 2007--13 July 2018 \\
\addlinespace[3pt]
Fire inventory comparison & Western North America & Region & 14--21 July 2017 \\
\addlinespace[3pt]
Monterey Bay irradiance & Monterey Bay, California & Transect & July climatology; reference years not specified \\
\addlinespace[3pt]
Crete thermal anomalies & Central Crete, Greece & Region & July--October 2021; July--October 2012--2021 baseline \\
\addlinespace[3pt]
Raikoke sulfur dioxide & East Asia--North Pacific search regions & Atmospheric plume & July 2019; profile on 24 July \\
\addlinespace[3pt]
Oil in sea ice & No geographic site specified & Idealized model & Not applicable \\
\addlinespace[3pt]
Cropland and pasture & Global common-valid land grid & Global raster & Circa 2000; inventory comparison for 1998--2002 \\
\addlinespace[3pt]
Longbasaba glacier and lake & Longbasaba, central-eastern Himalaya & Glacier--lake system & Outlines: 1988--2018; elevation: 1975--2000 and 2000--2016; climate: 1979--2018; velocity dates vary \\
\addlinespace[3pt]
Ocean particle export & Near Ocean Station Papa, northeast Pacific & Cruise stations & August--September 2018 \\
\addlinespace[3pt]
Greece nitrogen dioxide & Greece and six cities & Country and cities & March--April in 2019 and 2020 \\
\addlinespace[3pt]
Suez Canal pollution & Suez Canal, Egypt & Corridor & 23--29 March in 2017, 2018, 2019, and 2021 \\
\addlinespace[3pt]
Peatland restoration & Sumatra and Kalimantan & Region & Fire seasons in 2004, 2006, 2009, 2012, 2014, and 2015 \\
\addlinespace[3pt]
Nepal wind suitability & Nepal & Country & 2010 land cover; common analysis period not specified \\
\addlinespace[3pt]
Dam surroundings & Global dam cohort; surrounding rings & Global multiple sites & Site-specific paired years; earlier years 2001--2011, later years 2008--2018 \\
\addlinespace[3pt]
Tulu Moye thermal features & Tulu Moye, Ethiopia & Local region & 17 October 2014 \\
\addlinespace[3pt]
South American dams & South American dam inventory & Continent & Inventory compiled through 23 May 2020 \\
\addlinespace[3pt]
Oil palm extent & Combined Malaysia--Indonesia footprint & Two-country region & 2001--2016 \\
\addlinespace[3pt]
Catalina Lake outbursts & Catalina Lake, East Greenland & Lake & 1966--2016, irregular observation dates \\
\addlinespace[3pt]
Anthropogenic biomes & Global ice-free land & Global raster & 1700, 1800, 1900, and 2000 \\
\addlinespace[3pt]
Antarctic ultraviolet radiation & Palmer Station, Antarctica & Station & March 2017--March 2019; 2000--2008 baseline \\
\addlinespace[3pt]
Irrigation and heat & Indo-Gangetic Plain & Region & Nominal April--May 2004--2016 scenario period \\
\addlinespace[3pt]
African easterly jet & Southern Africa--southeastern Atlantic & Land--ocean region & August 2017, September 2016, October 2018; matching-month 2000--2018 baseline \\
\addlinespace[3pt]
Cape Point ozone and ultraviolet radiation & Cape Point, South Africa & Grid cell & 2007--2016 \\
\addlinespace[3pt]
Land disturbance & California--Nevada study window & Region & 1988--2022 \\
\addlinespace[3pt]
Liberian forest fragmentation & Liberia & Country & 2000--2018 \\
\addlinespace[3pt]
Mount Agung thermal radiance & Mount Agung summit, Bali & Summit region & 2015--2018; 2015--2016 comparison period \\
\addlinespace[3pt]
High Plains irrigation & High Plains Aquifer, United States & Region & 1984--2017; local trends for 1999--2017 \\
\addlinespace[3pt]
Direct land conversion & Land monitored by DIST-ALERT & Global sample & 2023 \\
\addlinespace[3pt]
Maize and soybean map comparison & Three study windows in North Dakota, Nebraska, and Pennsylvania & Multiple sites & 2022 \\
\addlinespace[3pt]
Aral Sea permanent water & Aral Sea study region, Kazakhstan and Uzbekistan & Region & 1984--2015 \\
\addlinespace[3pt]
Forest cover and disturbance & Boreal Plains window around Lesser Slave Lake & Region & Cover: 2006, 2012, 2016, 2022; disturbance cohorts: 2007--2011 \\
\addlinespace[3pt]
\end{longtable}
\endgroup

\section{Representative Scientific Workflows}
\label{app:workflows}
The Shanghai case combines satellite temperature and vegetation
observations with population, elevation, land-cover, and built-environment
data. Its harmonized pixel dataset supports local cooling estimates,
city-level aggregation, and consistency checks. The Galapagos case
uses annual sea-surface-temperature grids for spatial trends and
regional synthesis. Both require downstream analyses to preserve
the upstream data support.

The seven-task Longbasaba case connects glacier and lake time series,
stage identification, terminus retreat, surface lowering, ice velocity,
and climate variability before an integrated interpretation.
The Raikoke case combines horizontal SO$_2$ tracking with a lidar
profile to constrain plume location. Appendix~\ref{app:additional-results}
shows how an agent used the image-reading tool to check frame dates for
the horizontal tracking task. The Crete case evaluates
night-time land-surface-temperature anomalies and event-date overlap,
without treating temporal coincidence as seismic causation.
These workflows expose different scientific requirements within a
shared executable evaluation interface.

\section{Case-Grounded Challenges and Harness Design}
\label{app:harness-design}
The reported scores and case requirements motivate closer study of
execution reliability. The cases make several intervention targets
concrete. The following examples are drawn from task requirements;
they are proposed harness improvements, not measured explanations
of individual failures in the reported runs.

Scientific parameters should be persistent, inspectable state.
For Crete, the task requires a fixed grid, a defined background
period, quality-based scene retention, and a RETIRA threshold
strictly greater than 3. For the inundation comparison, modeled
building depth is counted with an inclusive 0.3\,m threshold.
A program may execute successfully while changing either rule.
A harness could store units, masks, reference periods, missing-data
rules, and threshold operators in a structured analysis
specification, then check each transformation against it.
Unspecified methodological choices should be resolved from
permitted documentation and scientific reasoning, with sensitivity
analysis when appropriate. Evaluation references should never be
used to tune those choices.

Recovery should follow scientific dependencies.
Galapagos trend estimates depend on the annual SST grids produced
earlier, while Longbasaba's later interpretation combines evidence
from several preceding tasks. A generic retry that silently changes
an input product or time interval can invalidate downstream files.
An artifact registry could track input identity, units, spatial
support, and producing operations, invalidate affected descendants,
and resume from the earliest inconsistent step. Small executable
checks of coverage, dimensional consistency, and required schemas
could detect such problems before an expensive analysis continues.

These proposals can be tested with matched harness interventions:
hold the model, task subset, and resource allowance fixed, then
change data-access planning, parameter checks, or recovery behavior.
The relevant outcome is increased scientific credit or task success
under the same budget, together with fewer unsupported or
inconsistent artifacts. The current model--harness comparison
motivates these experiments but does not substitute for them.

\subsection{A comparison across harnesses on Catalina Lake}
\label{app:cross-harness-case}
The first task asks the agent to use dated satellite estimates of lake
level to bracket abrupt drawdowns. We compare supplemental runs of
GPT-6-Luna with Codex and Claude Code on the same case using the same
task definitions, rubric, and execution budgets. Both agents retrieved
the same workbook. With Codex, the agent parsed numeric dates from the
workbook XML, produced a dated series, and computed the drawdown
brackets. With Claude Code, the agent inspected the XML after encountering
a missing spreadsheet library, but its parser assumed text dates and
failed to produce a usable dated series. The selected submissions for
the first task scored 94.4 and 7.5 out of 100, respectively. The Codex run
passed all three tasks, while the Claude Code run passed none. The paired
observation illustrates a difference in how the two agent systems handled
an input format. It does not isolate the effect of a particular harness
component.

\section{Metric Definitions and Reporting Details}
\label{app:metric-details}
This appendix specifies the calculations underlying the reported metrics.
For a fixed model--harness configuration, let $c$, $t$, and $i$ index
cases, tasks, and atomic rubric items (leaves in the rubric hierarchy).
Branch scores lie in $[0,1]$;
performance columns are reported on a $0$--$100$ scale. Task allocations
$b_{ct}$ follow the frozen rubric, as in Eq.~\ref{eq:case-score}.

\paragraph{Leaf and branch scores.}
Let $q_{cti}$ be the awarded leaf ratio and $v_{cti}>0$ its weight.
The evaluator reads the first available ratio from \texttt{score},
\texttt{completion}, or \texttt{earned\_points}/\texttt{allocated\_points},
and clips it to $[0,1]$. The weight is the positive allocated-point value,
otherwise a positive explicit weight, otherwise one. For branch
$B\in\{A,C\}$,
\begin{equation}
B_{ct}=\frac{\sum_{i\in\mathcal L_{ct}^{B}}v_{cti}q_{cti}}
                 {\sum_{i\in\mathcal L_{ct}^{B}}v_{cti}},
\qquad q_{cti}=\min\{1,\max\{0,r_{cti}\}\}.
\label{eq:appendix-branch}
\end{equation}
Here $r_{cti}$ is the item credit returned by the evaluator before
clipping (e.g., two points out of four correspond to 0.5). Branches $A$
and $C$ assess answers and artifact correctness, respectively.
Missing or empty evaluation outputs and submission-gated failures receive
zero credit; a branch explicitly marked not applicable is excluded, not
scored as zero.

\paragraph{Task-level Rubric and case aggregation.}
First compute the Rubric for each task. The answer score supplies
the full task Rubric when artifact correctness is explicitly marked not
applicable. A missing required artifact is scored under the artifact rubric.
\begin{equation}
R_{ct}=\begin{cases}
A_{ct}, & \text{if artifact correctness is not applicable},\\
0.5A_{ct}+0.5C_{ct}, & \text{otherwise}.
\end{cases}
\label{eq:appendix-rubric}
\end{equation}
For $X\in\{A,C,R\}$, let $T_c^X$ contain the applicable tasks and
$\mathcal C^X$ the cases with an applicable score. Retaining the frozen
allocations gives
\begin{equation}
X_c=100\frac{\sum_{t\in T_c^X}b_{ct}X_{ct}}
                  {\sum_{t\in T_c^X}b_{ct}},
\qquad
\overline X=\frac{1}{|\mathcal C^X|}\sum_{c\in\mathcal C^X}X_c.
\label{eq:appendix-macro}
\end{equation}
Equal task allocations reduce the first expression to a task mean.
The Answer, Artifact correctness, and Rubric columns report
$\overline A$, $\overline C$, and $\overline R$, respectively. The Rubric combines scores within each task before averaging. The
reported artifact average uses only tasks with an applicable artifact
score. Averaging the two displayed branch columns would therefore use
different denominators and can yield a different value. For example,
consider two equally weighted tasks, with all scores on a $0$--$100$
scale. The first earns $A=80$ and $C=40$, giving a Rubric of 60.
The second earns $A=100$ and has no applicable artifact score, giving
a Rubric of 100. The case Rubric is 80, while its reported branch
averages are 90 for Answer and 40 for artifact correctness.

EarthArena
contains 36 cases and 129 tasks. Table~\ref{tab:main-results} summarizes
25--32 cases per configuration with valid reported scores.

\paragraph{Execution cost.}
Costs include all actual attempts, including unsuccessful ones. For
resource $K\in\{\text{tokens},\text{seconds},\text{rounds}\}$ and attempt set
$\mathcal A_{ct}$,
\begin{equation}
K_{ct}=\sum_{a\in\mathcal A_{ct}}K_{cta},
\qquad K_c=\frac{1}{|T_c|}\sum_{t\in T_c}K_{ct},
\qquad \overline K=\frac{1}{|\mathcal C|}\sum_{c\in\mathcal C}K_c.
\label{eq:appendix-cost}
\end{equation}
Displayed token counts are $\overline K_{\mathrm{tokens}}/10^4$ and minutes
are $\overline K_{\mathrm{seconds}}/60$; rounds are unscaled. When token
coverage is below 90\%, missing counts are estimated using tokens per round
from the same model--harness configuration, or the same model under another
harness when that stream is unavailable. Unresolved token counts remain
not available; time and rounds are not imputed this way. Token accounting
(including cached or reasoning tokens), timing endpoints, and round
boundaries must be retained with the execution artifacts. Monetary costs
are not reported.

\end{document}